\documentclass{article} 
\usepackage{plato_preprint,times}

\usepackage{amsmath,amsfonts,bm}

\def\eqref#1{equation~\ref{#1}}

\def\1{\bm{1}}

\DeclareMathAlphabet{\mathsfit}{\encodingdefault}{\sfdefault}{m}{sl}
\SetMathAlphabet{\mathsfit}{bold}{\encodingdefault}{\sfdefault}{bx}{n}

\usepackage{hyperref}
\usepackage{graphicx}
\usepackage{multirow}
\usepackage{pifont}
\usepackage{booktabs}
\usepackage{tabularx}
\usepackage{booktabs}
\usepackage{array}
\usepackage{makecell}
\usepackage{array}

\newcommand{\cmark}{\ding{51}} 
\newcommand{\xmark}{\ding{55}} 
\usepackage{url}
\usepackage[table]{xcolor}
\usepackage{booktabs}
\definecolor{tablebest}{HTML}{E2DBEB}
\definecolor{tablesecond}{HTML}{F1EFF6}
\definecolor{tablegroup}{HTML}{F1EFF6}
\definecolor{platoPurple}{HTML}{7B6494}
\usepackage{enumitem}

\title{PLATO: A Unified World-State Representation\\for VLA Perception and Prediction}

\author{%
    {\bfseries
    Yuyin Yang\textsuperscript{1,5},
    Zherui Qiu\textsuperscript{2,5},
    Junhao Cai\textsuperscript{5},
    Ran Yu\textsuperscript{5},
    Yihong Wu\textsuperscript{5},
    Can Zhao\textsuperscript{3,5},\\[3pt]
    Yulong Zhang\textsuperscript{4,5},
    Duo Han\textsuperscript{5},
    Tong Wang\textsuperscript{5},
    Qingwen Luo\textsuperscript{5},
    Ruyi Gan\textsuperscript{5,\dag},
Hao Wang\textsuperscript{5,\dag}\\[6pt]}
{\small\normalfont
\textsuperscript{1}Fudan University\quad
\textsuperscript{2}University of Science and Technology of China\quad
\textsuperscript{3}Shanghai Jiao Tong University\\[2pt]
\textsuperscript{4}Peking University\quad
\textsuperscript{5}X Square Robot\quad
\textsuperscript{\dag} Corresponding authors\\[2pt]
Project page: \href{https://yuyinyang3y.github.io/PLATO/}{\textbf{\textcolor{platoPurple}{\nolinkurl{https://yuyinyang3y.github.io/PLATO/}}}}}
}

\hypersetup{
    pdftitle={PLATO: A Unified World-State Representation for VLA Perception and Prediction},
    pdfauthor={Yuyin Yang, Zherui Qiu, Junhao Cai, Ran Yu, Yihong Wu, Can Zhao, Yulong Zhang, Duo Han, Tong Wang, Qingwen Luo, Ruyi Gan, Hao Wang}
}

\newcommand{\method}{\textsc{PLATO}}

\iclrfinalcopy 
\begin{document}

\maketitle

\begin{abstract}
As in Plato's allegory of the cave, vision-language-action (VLA) models
learn from 2D visual projections, while the underlying physical world
state remains implicit.
We introduce \method{} (\textbf{P}hysical \textbf{L}anguage for
\textbf{A}ction through \textbf{T}okenized \textbf{O}bservations),
a unified world-state representation for VLA perception and prediction.
Learned from multi-view observations with geometric, semantic, and
forward--inverse dynamics supervision, \method{} preserves 3D structure,
semantics, and interaction-relevant information in a compact form.
Continuous features or embeddings of discrete codes provide
current-state context, and 128 discrete state tokens serve as
autoregressive future-state targets alongside action supervision.
Both roles leverage the VLM's native conditioning and next-token
prediction paradigm, without specialized dense prediction branches.
Across VLA pretraining and post-training on three simulation benchmarks
and four real-world tasks, \method{} improves manipulation success
and robustness.
Future-state supervision raises average real-world success by 11.7 and 25.4\% under nominal and randomized conditions,
respectively, and current-state context further improves viewpoint
robustness, with a 40\% gain over supervision alone
in flower insertion.
Beyond performance, our analyses show that \method{} reshapes VLA
representations: geometry becomes more linearly accessible
and RGB embeddings more consistent across viewpoints, revealing that
explicit world-state inputs and targets substantially alter the
physical structure learned by the VLA from robot data.
\end{abstract}

\begin{figure}[h]
    \centering
    \includegraphics[width=0.96\linewidth]{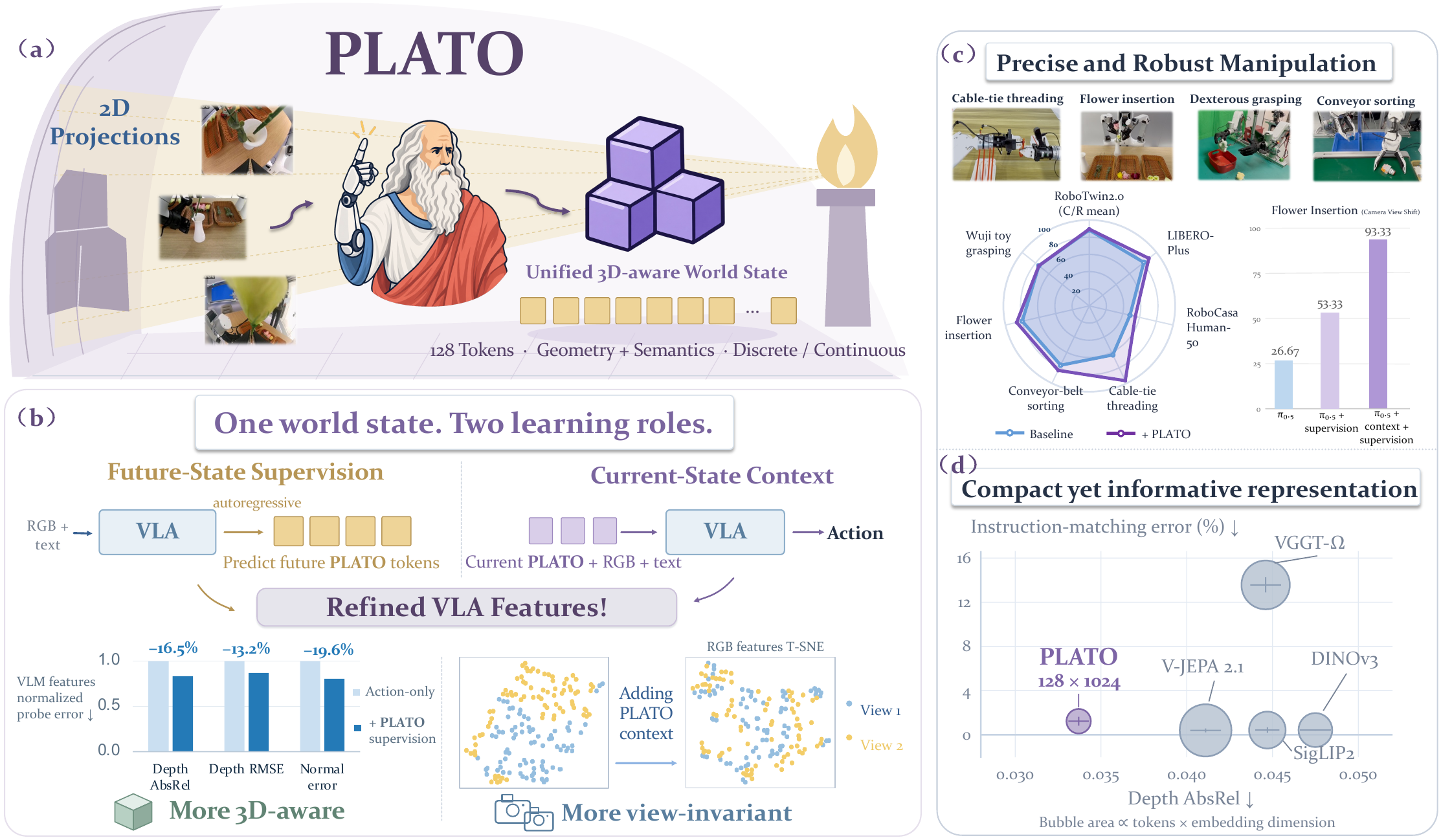}
    \caption{\textbf{\method{}: a unified world-state representation for VLA
    perception and prediction.}
    \textbf{(a)} Multi-view RGB is compressed into 128 tokens encoding
    geometry, semantics, and interaction-relevant information.
    \textbf{(b)} Supervision and context enhance geometric encoding
    and cross-view consistency in VLM features.
    \textbf{(c)} Simulation and real-world tests show improved
    manipulation success and robustness.
    \textbf{(d)} \method{} balances geometric fidelity,
    semantic alignment, and compactness.}
    \label{fig:teaser}
\end{figure}
\section{Introduction}
\label{sec:introduction}

Robot manipulation translates human intent into controlled changes
in the physical world.
To this end, vision-language-action (VLA) models learn the conditional
action distribution $p(A\mid V,L)$ from large-scale robot data~\citep{brohan2023rt2,kim2024openvla,black2024pi0}.
However, this formulation leaves a central abstraction implicit: the physical world state underlying 2D observations.
Without this representation,
the connections between perception, intent, control and world dynamics remain implicit in the mapping from vision and language to action.

Recent work approaches this problem through richer perception and
broader supervision.
Geometry-aware VLAs introduce spatial information into policy inputs
\citep{zhen20243dvla,qu2025spatialvla,li2025pointvla}, while predictive
approaches train policies to anticipate visual or geometric outcomes
alongside actions
\citep{cen2025rynnvla,ye2026dreamzero,bi2026motus,lingbotvla2}.
However, incorporating multiple heterogeneous geometric and semantic signals
through separate inputs and prediction targets can complicate their
alignment with vision, language, and action.
We instead seek a compact shared representation that unifies these
signals into a fourth modality for VLA learning.

We introduce \method{}: \textbf{P}hysical \textbf{L}anguage for
\textbf{A}ction through \textbf{T}okenized \textbf{O}bservations (Figure~\ref{fig:teaser}).
Learned scene queries compress multi-view VGGT-$\Omega$ features
\citep{wang2026vggtomega} into 128 scene slots, represented continuously
or quantized into discrete state codes.
Depth, pointmap, and dense semantic reconstruction preserve spatial
structure and semantic content, while forward and inverse dynamics
encourage the representation to retain interaction-relevant information.
Together, these objectives produce a compact state abstraction tailored
to perception, prediction, and control.

Once learned, the tokenizer is frozen and reused directly within the
VLM's native sequence-modeling framework.
Discrete state codes provide autoregressive future-state supervision
alongside action learning, while continuous features or discrete code embeddings
serve as current-state context together with RGB and language.
Thus, the same learned state can be both conditioned and predicted without
specialized dense prediction branches.

Across three simulation benchmarks and four real-world tasks,
\method{} improves manipulation accuracy and robustness.
Future-state supervision raises average real-world success by
11.7 percentage points under nominal conditions and 25.4 under
randomization.
In cable-tie threading, which requires 1--2\,mm alignment accuracy,
a $\pi_{0.5}$ model with \method{} supervision incurs only one failure
during a 30-minute continuous run.
Current-state context further improves viewpoint robustness, with
a 40-point gain over supervision alone in flower insertion.
Ablations examine key design choices, while comparisons with
VGGT-$\Omega$~\citep{wang2026vggtomega}, DINOv3~\citep{siméoni2025dinov3}, SigLIP2~\citep{tschannen2025siglip2multilingualvisionlanguage}, and V-JEPA 2.1~\citep{murlabadia2026vjepa21unlockingdense} demonstrate a favorable
balance of compactness, geometric fidelity, and semantic alignment.

Beyond success rates, \method{}
induces marked changes in VLA representations.
Matched probes on frozen checkpoints show that \method{} supervision
makes depth and surface orientation more decodable from
VLM features, while context-augmented policies exhibit reduced
view-dependent clustering in their RGB features.
Together, these results show that introducing world state as an explicit
VLA modality through context or supervision reshapes the
representations learned from robot data: \method{} drives VLA features toward stronger 3D awareness and cross-view consistency,
supporting more precise and robust manipulation.

Our contributions are threefold:
\textbf{(1) A compact world-state representation for manipulation.} \method{} encodes multi-view observations into continuous features
and 128 discrete state codes using geometric, semantic, and dynamics objectives;
\textbf{(2) A shared interface for VLA perception and prediction.} A frozen tokenizer provides a shared representation for current-state
conditioning and autoregressive future-state supervision;
\textbf{(3) Evidence of improved control and altered VLM representations.} Simulation and real-world experiments establish downstream gains, while representation analyses reveal improved geometric decodability and greater cross-view consistency.

\section{Related Work}
\label{sec:related_work}

\paragraph{Geometry-aware VLA models.}
Spatial grounding is pursued through both input augmentation and
feature supervision.
SpatialVLA adds 3D position encodings to visual tokens
\citep{qu2025spatialvla}, while PointVLA injects point-cloud features
into the action expert \citep{li2025pointvla}.
Spatial Forcing instead aligns intermediate VLA features with
representations from a pretrained geometric model
\citep{li2025spatialforcing}.
More recently, VGA formulates robotic manipulation as a
vision-to-geometry mapping and conditions action generation on pretrained
3D representations \citep{song2026vga}.
We address a complementary question: how to compress multiple rich geometric
features into a unified manipulation-oriented scene representation.
\method{} aggregates multi-view information into a fixed token budget,
with semantic and dynamics objectives guiding what survives compression.

\paragraph{Predictive learning for robotic manipulation.}
Predicting visual outcomes provides supervision beyond action imitation.
3D-VLA connects an LLM to diffusion models for goal-image and point-cloud
generation \citep{zhen20243dvla}, while Seer conditions inverse dynamics
on forecasted visual states \citep{tian2025seer}.
FLARE aligns diffusion-policy features with future observation
embeddings \citep{zheng2025flare}, and LingBot-VLA 2.0 distills
current and future queries using depth and DINO-Video teachers
\citep{lingbotvla2}.
Our distinction lies in the prediction interface:
\method{} turns future-state learning into discrete next-token prediction rather
than dense generation or continuous feature alignment.

\paragraph{Discrete visual and action representations.}
TiTok compresses images into short
one-dimensional token sequences \citep{yu2024titok}.
For robot learning, LAPA \citep{ye2024lapa} and UniVLA
\citep{bu2505univla} derive latent actions from frame transitions
to support policy pretraining.
G0.5 further uses a cross-embodiment action tokenizer and a unified
autoregressive stream for reasoning and action prediction
\citep{liu2026g05autoregressivestreamrobot}.
\method{} instead tokenizes the physical scene,
rather than image appearance alone or motion between observations.
Its codes describe the state in which manipulation occurs,
requiring neither an action input nor a future observation.
\section{Method}
\label{sec:method}

\begin{figure}[tbp]
\centering
\includegraphics[width=\linewidth]{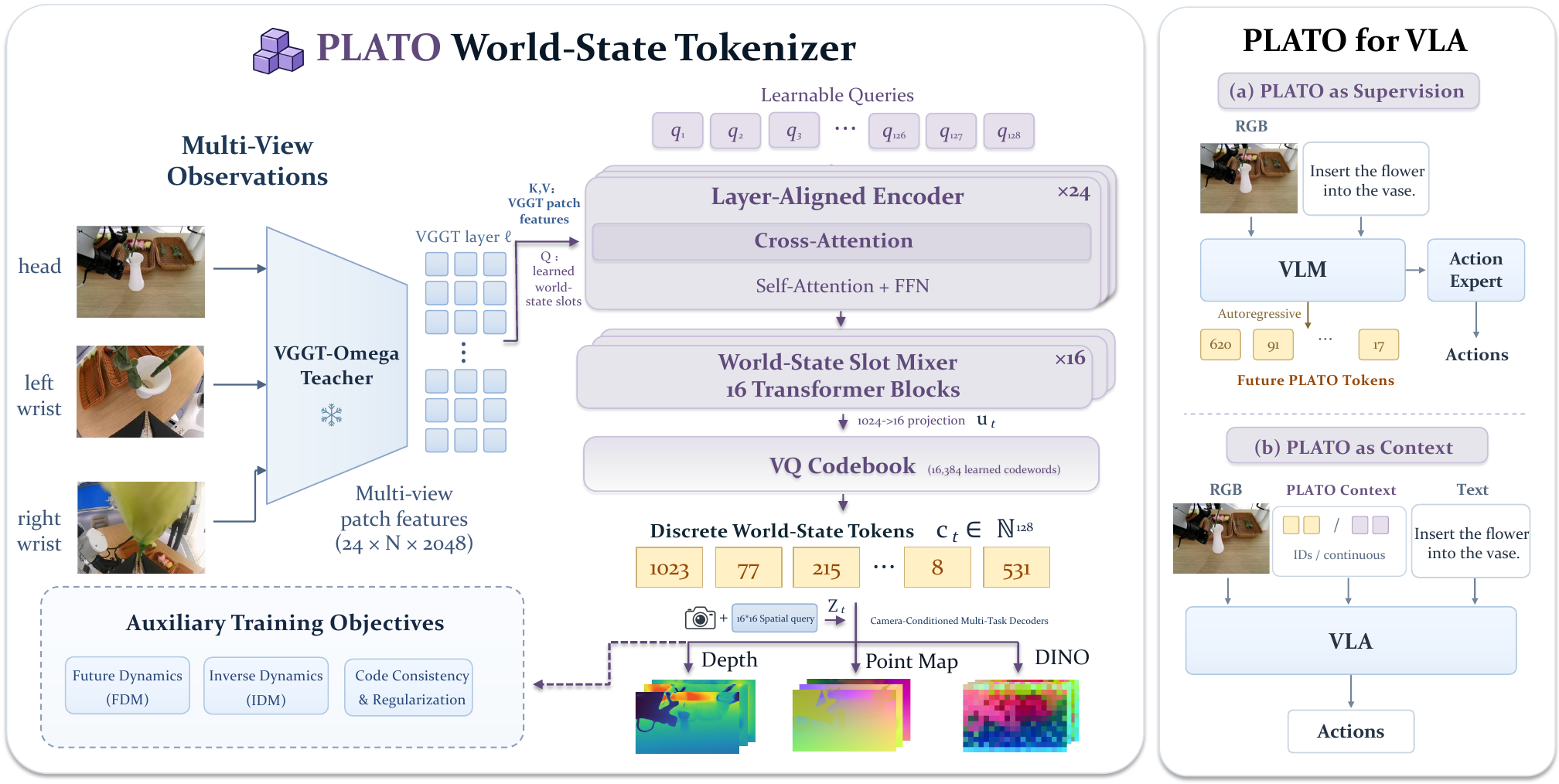}
\caption{\textbf{The \method{} world-state interface.}
Learned queries compress multi-view features into continuous and
discrete states through reconstruction, dynamics, and consistency
training.
The frozen tokenizer then supplies future-state targets and current-scene
context for VLAs.}
\label{fig:plato-main}
\end{figure}

We introduce \method{}, a compact world-state interface for VLA models (Figure~\ref{fig:plato-main}) that compresses multi-view observations while preserving geometry, semantics, and manipulation-relevant information. Its continuous features and discrete state tokens support both perceptual context and autoregressive future-state prediction. We describe its construction in Section~\ref{sec:formulation}, learning objectives in Section~\ref{sec:tokenizer_learning}, and VLA integration in Section~\ref{sec:plato_vla_interface}.

\vspace{-2mm}

\subsection{Tokenizing Multi-View World States}
\label{sec:formulation}

Given multi-view RGB observations $x_t$ at time $t$, a frozen
VGGT-$\Omega$ backbone extracts hierarchical patch features.
We compress these features into 128 learned scene queries through
successive cross-attention blocks, each reading the corresponding
backbone layer across views.
A stack of self-attention blocks integrates information across scene
tokens, which are then mapped to pre-quantization features through
a learned projection.

To make this representation usable as categorical prediction targets,
we quantize each feature using a vector-quantized codebook
\citep{vandenoord2017vqvae}:
\begin{equation}
U_t=E(x_t),
\qquad
c_{t,i}=\operatorname*{arg\,max}_{k}
\operatorname{cos}(u_{t,i},e_k),
\label{eq:plato_quantization}
\end{equation}
where $E$ denotes the encoding pipeline, $u_{t,i}$ is its $i$-th
pre-VQ feature, and $e_k$ is a codebook vector.
The tokenizer exposes both $U_t$ and the discrete sequence
$\mathbf{c}_t=(c_{t,1},\ldots,c_{t,128})$.
A learned recovery decoder maps the selected codebook vectors back
to scene features, denoted $Z_t$.
Reconstruction and dynamics objectives operate on these recovered
quantized features, requiring useful information to survive the
discrete bottleneck.

\subsection{Learning Geometry, Semantics, and Action Relevance}
\label{sec:tokenizer_learning}

\paragraph{Preserving spatial and semantic content.}
The compressed representation should retain both spatial structure
and scene content. We therefore use a camera-conditioned decoder to reconstruct depth,
pointmaps, and patch-wise DINO features from $Z_t$, with targets
provided by the frozen VGGT-$\Omega$ teacher.
Camera roles and available calibration condition the per-view readout.
The reconstruction objective averages the three losses over current
and future observations:
\begin{equation}
\mathcal{L}_{\mathrm{rec}}
=\frac{1}{2}\sum_{\tau\in\{t,t+h\}}
\left(
\lambda_d\mathcal{L}_{\mathrm{depth}}^{\tau}
+\lambda_p\mathcal{L}_{\mathrm{pointmap}}^{\tau}
+\lambda_g\mathcal{L}_{\mathrm{DINO}}^{\tau}
\right).
\label{eq:plato_reconstruction}
\end{equation}
Depth uses confidence-weighted Smooth-$L_1$ in log space, pointmaps
use validity-masked Smooth-$L_1$, and DINO features use mean patch-wise
cosine distance.
Together, these complementary targets constrain geometry and semantics.

\paragraph{Connecting scene changes to robot motion.}
Reconstruction alone does not explicitly identify which information
matters for manipulation.
We therefore link the compressed scene representation to recorded
robot-state transitions through forward and inverse dynamics,
following predictive manipulation models
\citep{tian2025seer}.
Let $s_t$ denote the absolute robot state, comprising end-effector
poses and gripper states, and let $h$ denote the temporal interval.
The forward-dynamics model $F$ predicts future scene features given
the current representation and robot-state transition; the
inverse-dynamics model $I$ recovers the future robot state from
current and future scene features:
\begin{equation}
\mathcal{L}_{\mathrm{FDM}}
=\ell_f\!\left(F(Z_t,s_t,s_{t+h},h),\operatorname{sg}(Z_{t+h})\right),
\qquad
\mathcal{L}_{\mathrm{IDM}}
=\ell_s\!\left(I(Z_t,Z_{t+h},s_t,h),s_{t+h}\right).
\label{eq:plato_dynamics_losses}
\end{equation}
Here, $\ell_f$ combines Smooth-$L_1$ and cosine distance,
$\ell_s$ is masked Smooth-$L_1$, and $\operatorname{sg}$ denotes
stop-gradient.
Both objectives act on the recovered quantized features, encouraging
the limited token budget to retain information connecting robot
motion to physical scene changes.

\paragraph{Training the discrete interface.}
We first train the continuous encoder with current-scene reconstruction,
then introduce quantization and jointly train reconstruction and
dynamics prediction.
Commitment ($\mathcal{L}_{\mathrm{com}}$) and codebook-diversity losses ($\mathcal{L}_{\mathrm{div}}$) regularize the bottleneck.
To stabilize encoding under incomplete or noisy observations,
we apply view dropout and Gaussian noise and match augmented outputs
to detached clean references: $\mathcal{L}_{\mathrm{code}}$ is
cross-entropy on augmented code predictions using clean IDs as labels,
while $\mathcal{L}_{\mathrm{feat}}$ aligns augmented and clean pre-VQ
features through cosine distance.

The full tokenizer objective is
\begin{equation}
\mathcal{L}_{\mathrm{tokenizer}}
= \mathcal{L}_{\mathrm{rec}}
+ \lambda_F \mathcal{L}_{\mathrm{FDM}}
+ \lambda_I \mathcal{L}_{\mathrm{IDM}}
+ \lambda_{\mathrm{com}} \mathcal{L}_{\mathrm{com}}
+ \lambda_{\mathrm{div}} \mathcal{L}_{\mathrm{div}}
+ \lambda_{\mathrm{code}} \mathcal{L}_{\mathrm{code}}
+ \lambda_{\mathrm{feat}} \mathcal{L}_{\mathrm{feat}}.
\label{eq:plato_tokenizer_loss}
\end{equation}
We optimize the student encoder, bottleneck projections, recovery
decoder, and prediction heads while keeping VGGT-$\Omega$ frozen
and updating the codebook by exponential moving average. 

\subsection{\method{} as Supervision and Context}
\label{sec:plato_vla_interface}

Once trained, the tokenizer is frozen and reused in two complementary
roles: predicting future world states and conditioning on the current
scene.

\paragraph{Future-state supervision.}
We encode observations $h$ control steps ahead into discrete
targets $\mathbf{c}_{t+h}$ and train the VLM to predict them
alongside actions~\citep{zhen20243dvla,lingbotvla2}.
Let $\mathcal{I}_t$ denote the current policy inputs, including RGB
observations, language instructions, and robot state.
The auxiliary prediction loss and joint VLA objective are
\begin{equation}
\mathcal{L}_{S}
=-\frac{1}{128}\sum_{i=1}^{128}\log p\!\left(
c_{t+h,i}\mid\mathcal{I}_t,c_{t+h,<i}
\right),
\qquad
\mathcal{L}_{\mathrm{VLA}}
=\mathcal{L}_{\mathrm{action}}+\lambda_S\mathcal{L}_S.
\label{eq:plato_future_supervision}
\end{equation}
The original action objectives and their weights remain unchanged.
Attention masking prevents the action branches from accessing the
future-state branch, allowing supervision to shape the shared VLM
without supplying future information to action prediction.
Deployment retains the original
policy inputs and requires neither \method{} encoding nor
future-token generation.

\paragraph{Current-scene context.}
The same representation can also provide additional perceptual context
for VLA training.
We encode current observations and map continuous features $U_t$ through
a trainable linear projection, or discrete IDs $\mathbf{c}_t$ through a
trainable VLM embedding table distinct from the tokenizer's VQ codebook.
The resulting tokens supplement RGB and language inputs for action prediction.
Thus, supervision shapes what the VLM learns, while context provides
additional scene information for control.

\section{Experiments}
\label{sec:experiments}

We evaluate \method{} as future-state supervision
(Section~\ref{sec:experiments_prediction}) and current-scene context
(Section~\ref{sec:experiments_perception}) in real-world and simulated
manipulation.
We then analyze how \method{} supervision and context shape VLM
representations, focusing on 3D awareness and cross-view consistency
(Section~\ref{sec:why}).
Finally, we compare \method{} with alternative representations
and prediction interfaces, and ablate dynamics supervision and
training-source coverage (Section~\ref{sec:ablation}).

\subsection{Prediction: \method{} as Supervision}
\label{sec:experiments_prediction}

\subsubsection{Real-World Post-Training}

\begin{figure}[htbp]
\centering
\includegraphics[width=\linewidth]{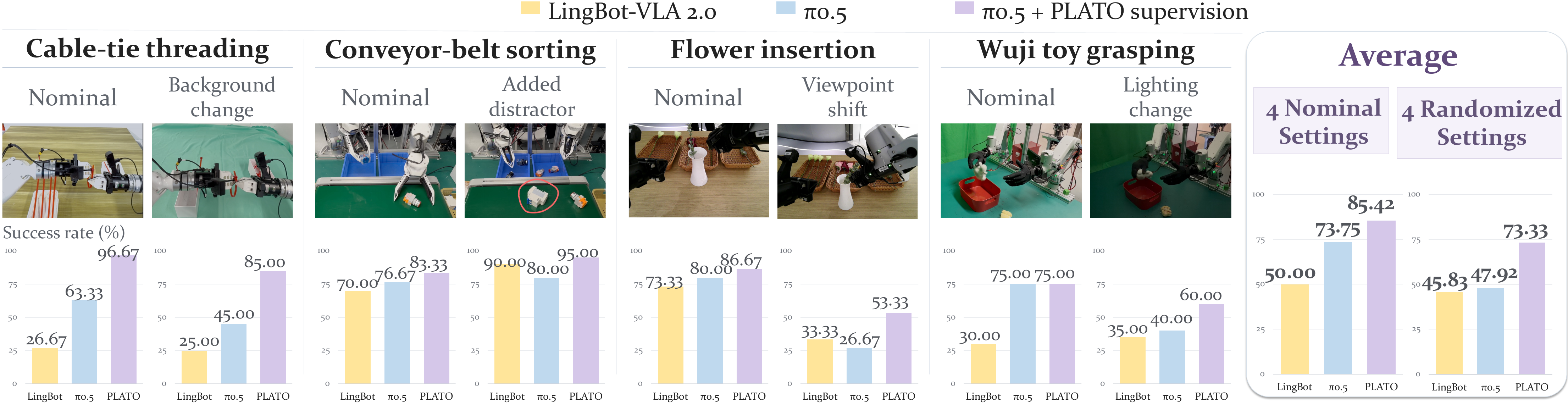}
\caption{\textbf{Real-world post-training with \method{} supervision.}
Top: nominal and randomized settings for four manipulation tasks.
Bottom: success rates (\%) for LingBot-VLA 2.0~\citep{lingbotvla2},
$\pi_{0.5}$~\citep{black2025pi05}, and
$\pi_{0.5}$ with \method{} supervision.}
\label{fig:prediction_realworld}
\end{figure}

\paragraph{Experimental setup.}
We post-train $\pi_{0.5}$ for 20k steps with or without
\method{} supervision on four real-world tasks excluded from tokenizer
training: cable-tie threading, conveyor-belt sorting, Wuji dexterous-hand
toy grasping, and sequential insertion of three flowers.
Each task is evaluated under nominal and randomized conditions,
with perturbations covering tablecloth changes, distractors,
lighting variations, and camera viewpoint shifts.
We also evaluate LingBot-VLA 2.0~\citep{lingbotvla2}, a closely related baseline that similarly augments action learning with current- and future-state perceptual supervision, using dual-query distillation from LingBot-Depth and DINO-Video.

\paragraph{Results.}
\method{} supervision improves nominal manipulation and, more strongly,
robustness under randomization (Figure~\ref{fig:prediction_realworld}).
Task-averaged success increases from 73.75\% to 85.42\% under nominal
conditions and from 47.92\% to 73.33\% under randomization, with gains
in all four randomized settings.
Cable-tie threading benefits most: success rises from 63.33\% to 96.67\%
under nominal conditions and from 45.00\% to 85.00\% with background
changes.
The supervised policy typically inserts the tie on its first attempt,
consistent with more reliable spatial alignment.
It also outperforms LingBot-VLA 2.0 in all eight settings, with
task-averaged advantages of 35.42 and 27.50 percentage points
under nominal and randomized conditions, respectively. These gains are consistent with the benefit of consolidating geometric
and semantic supervision into a compact, interaction-relevant state vocabulary rather than predicting separate dense perceptual targets. 

\subsubsection{Pretraining Effects}
\label{sec:pretraining_effects}
\vspace{-4mm}
\begin{table}[htbp]
\centering
\small
\setlength{\tabcolsep}{4pt}
\renewcommand{\arraystretch}{1.15}
\caption{\textbf{Pretraining effects of \method{} supervision.}
Success rates (\%) are shown for clean/randomized (C/R) RoboTwin2.0,
LIBERO-Plus, and RoboCasa Human-50.
}
\label{tab:prediction_midtraining}

\begin{tabular*}{\linewidth}{@{\extracolsep{\fill}}lccc@{}}
\toprule
\shortstack[l]{Model /\\pretraining objective}
& \shortstack{RoboTwin2.0\\Clean / Randomized}
& LIBERO-Plus
& \shortstack{RoboCasa\\Human-50} \\
\midrule
\rowcolor{tablegroup}
\multicolumn{4}{l}{\textbf{(a) Published policies (reference)}} \\

$\pi_{0.5}$~\citep{black2025pi05} & 82.7 / 76.8 & 77.4 & 41.4 \\
StarVLA~\citep{community2026starvla} & 88.2 / 88.3 & 77.0 & -- \\
ABot-M0~\citep{yang2026abot} & 86.1 / 85.1 & 80.5 & -- \\
Being H0.5~\citep{luo2026being} & -- & 78.5 & \cellcolor{tablesecond}53.5 \\
LingBot-VLA~\citep{wu2026pragmatic} & 86.5 / 85.3 & -- & -- \\
InternVLA-A1.5~\citep{ma2026internvlaa15}
& \cellcolor{tablebest}93.3 / 93.0
& \cellcolor{tablesecond}84.8 & -- \\

\midrule
\rowcolor{tablegroup}
\multicolumn{4}{l}{\textbf{(b) Our downstream evaluations}} \\

Actions only & 88.08 / 88.60 & 81.25 & 48.67 \\
\textbf{Actions $+$ \method{} supervision}
& \cellcolor{tablesecond}\textbf{89.72 / 89.18}
& \cellcolor{tablebest}\textbf{88.82}
& \cellcolor{tablebest}\textbf{55.00} \\
Gain (percentage points)
& +1.64 / +0.58 & +7.57 & +6.33 \\
\bottomrule
\end{tabular*}
\end{table}
\vspace{-4mm}

\paragraph{Experimental setup.}
Starting from the same pretrained Wall-OSS~\citep{yu2026wall} checkpoint, we train
action-only and \method{}-supervised variants for 70k steps on the same
mixture of approximately 1.01M multi-embodiment episodes.
Both checkpoints are then post-trained on RoboTwin2.0~\citep{chen2025robotwin}, LIBERO~\citep{liu2023libero}, and
RoboCasa Human-50~\citep{nasiriany2024robocasa} under matched protocols using only action losses.
Models post-trained on LIBERO are evaluated on LIBERO-Plus~\citep{fei2025libero} for perturbation
robustness; RoboCasa Human-50 tests post-training with limited data.

\paragraph{Results.}
Table~\ref{tab:prediction_midtraining}(b) shows that \method{} supervision
during large-scale robot pretraining improves downstream success
across all three benchmarks.
The largest gain occurs on LIBERO-Plus, where the performance improves from 81.25\% to 88.82\% (+7.57 points) across six of seven categories, with the largest gains under perturbed initial states (+35.74), lighting changes (+4.12), and altered backgrounds (+5.76).
Future world state supervision may encourage the VLM to encode robot--object
geometry and task-relevant transitions, reducing reliance on incidental
visual shortcuts that action-only training may exploit.
Beyond LIBERO-Plus, \method{} improves success by 1.64 and 0.58 points
on clean and randomized RoboTwin2.0, respectively, and by 6.33 points
on RoboCasa Human-50 (48.67\% to 55.00\%), with the latter suggesting
more effective learning from limited data, potentially aided by richer
semantic and spatial information in the pretrained VLM features.

\subsection{Perception: \method{} as Context}
\label{sec:experiments_perception}

\paragraph{Experimental setup.}
We evaluate continuous pre-VQ context on LIBERO-Plus and discrete
context on real-world flower insertion.
For LIBERO-Plus, both variants start from the same
\method{}-supervised pretrained checkpoint
(Section~\ref{sec:pretraining_effects}) and undergo action-only
post-training with or without context.
For flower insertion, we compare $\pi_{0.5}$ with its
supervision-only and context-plus-supervision variants.
All three are trained at the same fixed camera viewpoint and
evaluated under nominal and shifted viewpoints.

\begin{table}[htbp]
\centering
\small
\caption{\textbf{Benefits of \method{} context on LIBERO-Plus.}
Success rates (\%) with and without continuous context across seven
perturbation categories. Overall is weighted by the number of evaluation
episodes in each category.}
\label{tab:perception_context}
\setlength{\tabcolsep}{10pt}
\renewcommand{\arraystretch}{1.15}

\resizebox{\linewidth}{!}{%
\begin{tabular}{@{}lcccccccc@{}}
\toprule
Post-training Method & Camera & Robot init. & Language & Lighting
& Background & Noise & Layout & Overall \\
\midrule
action only
& 80.30
& \cellcolor{tablebest}\textbf{84.13}
& 86.01
& 96.50
& 95.45
& 97.69
& 85.64
& 88.82 \\

$+$ context
& \cellcolor{tablebest}\textbf{85.99}
& 82.39
& \cellcolor{tablebest}\textbf{86.08}
& \cellcolor{tablebest}\textbf{96.58}
& \cellcolor{tablebest}\textbf{96.75}
& \cellcolor{tablebest}\textbf{97.75}
& \cellcolor{tablebest}\textbf{87.30}
& \cellcolor{tablebest}\textbf{89.88} \\
\bottomrule
\end{tabular}%
}
\end{table}
\vspace{-4mm}

\paragraph{Results.}
Context provides its clearest gains under viewpoint shifts.
On LIBERO-Plus, overall success rises from 88.82\% to 89.88\%
(+1.06 points), led by camera shifts (+5.69 points; Table~\ref{tab:perception_context}).
For flower insertion, discrete context adds 6.67 points under the nominal
view and 40 points under the shifted view relative to supervision alone (Figure~\ref{fig:plato-cross-view-tsne}(D)).
After the viewpoint change, the baseline often grasps too high on the
thin flower stem, whereas the context-augmented policy reaches lower
and grasps securely.
Together, these results suggest that \method{} context reduces
reliance on view-specific image-to-action correspondences.
Beyond supplying geometric information, we find that \method{} contexts also encourage
cross-view consistency in learned RGB representations(Sec~\ref{sec:analysis_context}).

\subsection{How \method{} Shapes VLM Representations}
\label{sec:why}

We conduct an in-depth study of how \method{} improves action accuracy and generalization. We find that PLATO changes what the VLM encodes: supervision makes geometry more linearly decodable, and context reduces view-dependent clustering.

\subsubsection{Supervision Strengthens Geometric Representations}
\label{sec:analysis_supervision}

\paragraph{Experimental setup.}
We compare the frozen 70k-step checkpoints pretrained with and
without \method{} supervision (Section~\ref{sec:pretraining_effects}).
Using identical RGB inputs and episode-disjoint splits, we fit
matched linear ridge probes to recover per-patch depth and
camera-frame surface normals.
We report errors averaged equally across six representation levels.
\vspace{-4mm}
\begin{table}[htbp]
\centering
\small
\caption{\textbf{Layer-averaged geometric readout from frozen VLMs.}
Errors are averaged equally over the vision merger, VLM layers 6/12/18/24,
and final normalized features; lower is better.}
\label{tab:geometry_probes_early_layers}
\setlength{\tabcolsep}{4pt}
\renewcommand{\arraystretch}{1.13}

\resizebox{0.9\linewidth}{!}{%
\begin{tabular}{lcccccc}
\toprule
\multirow{2}{*}{Benchmark}
& \multicolumn{2}{c}{Depth AbsRel $\downarrow$}
& \multicolumn{2}{c}{Depth RMSE $\downarrow$}
& \multicolumn{2}{c}{Normal error ($^\circ$) $\downarrow$} \\
\cmidrule(lr){2-3}
\cmidrule(lr){4-5}
\cmidrule(lr){6-7}
& Action-only & $+$ Scene sup.
& Action-only & $+$ Scene sup.
& Action-only & $+$ Scene sup. \\
\midrule
LIBERO
& 0.0977 & \cellcolor{tablebest}\textbf{0.0764}
& 0.1766 & \cellcolor{tablebest}\textbf{0.1530}
& 7.53 & \cellcolor{tablebest}\textbf{5.56} \\

RoboTwin
& 0.0573 & \cellcolor{tablebest}\textbf{0.0531}
& 0.0745 & \cellcolor{tablebest}\textbf{0.0700}
& 9.65 & \cellcolor{tablebest}\textbf{9.15} \\

RoboCasa
& 0.1595 & \cellcolor{tablebest}\textbf{0.1270}
& 0.1874 & \cellcolor{tablebest}\textbf{0.1496}
& 16.29 & \cellcolor{tablebest}\textbf{11.81} \\
\bottomrule
\end{tabular}%
}
\end{table}
\vspace{-4mm}
\paragraph{Analysis.}
\method{} supervision consistently improves geometric decodability (Table~\ref{tab:geometry_probes_early_layers}):
all three errors decrease on every benchmark and at every probed
representation level.
On RoboCasa, averaging across the six probe locations, depth AbsRel,
RMSE, and normal error decrease by 20.4\%, 20.2\%, and 27.5\%,
respectively.
The results indicate that \method{} supervision substantially
refines the VLM toward stronger 3D-aware representations, providing
a plausible representational basis for improved manipulation accuracy
and generalization. Full results are provided in Appendix~\ref{app:probe_protocol}.

\subsubsection{Context Promotes Cross-View Consistency}
\label{sec:analysis_context}

\paragraph{Experimental setup.}
We study the flower insertion task, training all policies at one camera viewpoint
and evaluating them under the training and shifted views.
We compare $\pi_{0.5}$, $+$ \method{} supervision, and
$+$ \method{} supervision $+$ context.
Using 82 progress-matched cross-view pairs, we mean-pool pre-transformer
RGB tokens and visualize them with PCA
followed by t-SNE.

\begin{figure}[htbp]
\centering
\includegraphics[width=\linewidth]{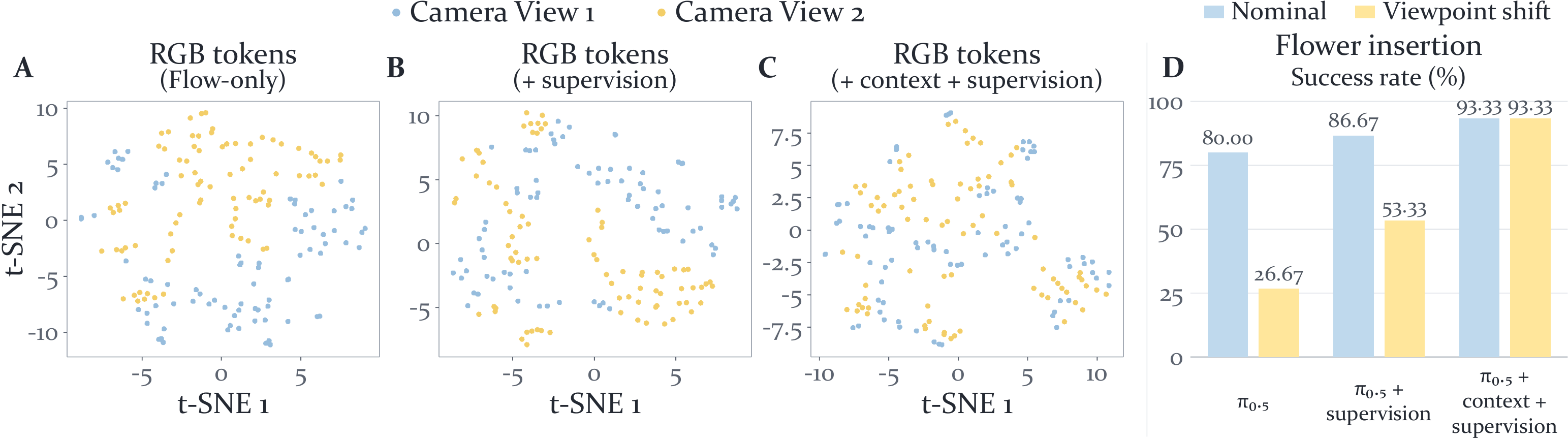}
\caption{\textbf{\method{} context promotes cross-view consistency in RGB features.}
\textbf{(A--C)} t-SNE of RGB features from the three variants; context
produces cross-view overlap.
\textbf{(D)} Context raises shifted-view success from 53.33\% to 93.33\%.}
\label{fig:plato-cross-view-tsne}
\end{figure}
\vspace{-4mm}
\paragraph{Analysis.}
Figure~\ref{fig:plato-cross-view-tsne} shows that context, not
supervision alone, narrows the cross-view feature gap.
The base $\pi_{0.5}$ RGB features form strongly view-dependent domains,
and this separation largely remains after adding \method{} supervision.
In contrast, adding \method{} context causes RGB features from the
training and shifted views to substantially overlap, despite the policy
being trained only at the original viewpoint.
This representation shift closely mirrors the behavioral result.
Adding context raises shifted-view success from 53.33\% to 93.33\%. This suggests that the viewpoint-robustness benefit of \method{} context
is not solely due to providing additional spatial input at inference;
it also substantially refines the VLM's visual representations toward
more viewpoint-invariant features. Detailed results are provided in Appendix~\ref{app:tsne_protocol}.

\subsection{Representation Comparisons and Ablations}
\label{sec:ablation}

We examine the information retained by the compact representation,
the choice of future-state targets, and the roles of dynamics
supervision and training-source coverage.

\subsubsection{Compactness, Geometry, and Semantics}
\label{sec:pre-mlp-baselines}
\begin{figure}[htbp]
\centering
\includegraphics[width=\linewidth]{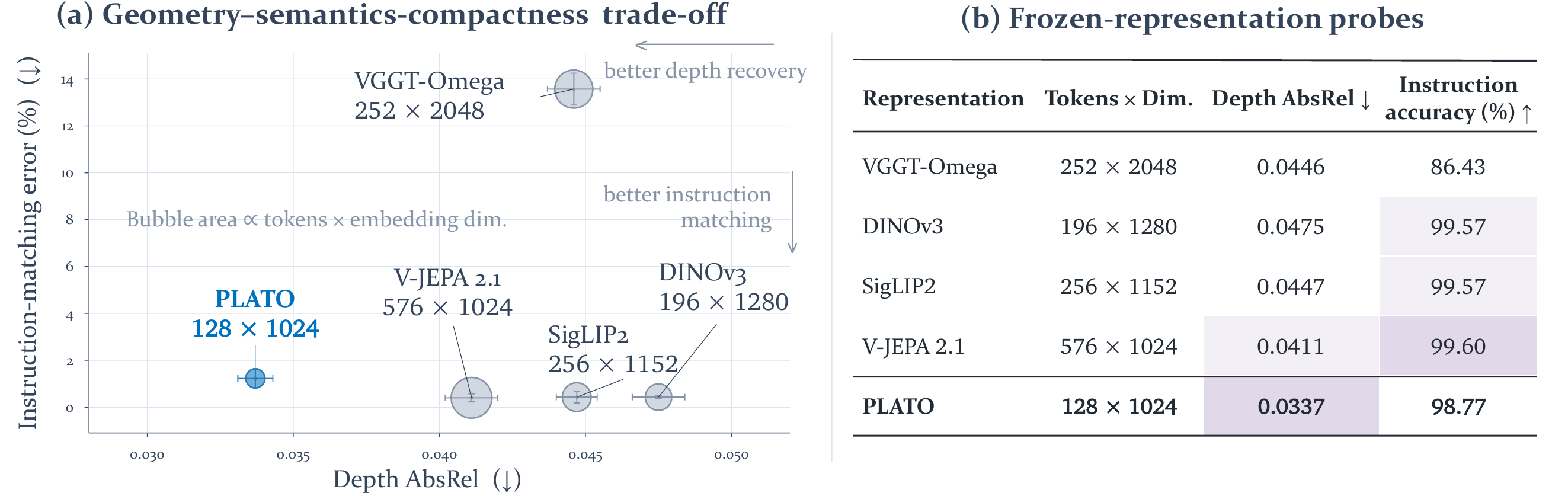}
\caption{\textbf{Geometry and instruction matching in compact representations.}
(a) Bubble area: native token count $\times$ embedding dimension; axes show depth AbsRel and instruction-matching error (lower left is better).
(b) Mean depth AbsRel and instruction accuracy across three seeds.}
\label{fig:plato-probe}
\end{figure}

\paragraph{Experimental setup.}
We compare frozen \method{}, VGGT-$\Omega$~\citep{wang2026vggtomega},
DINOv3~\citep{siméoni2025dinov3},
SigLIP2~\citep{tschannen2025siglip2multilingualvisionlanguage},
and V-JEPA 2.1~\citep{murlabadia2026vjepa21unlockingdense}
representations using matched depth and instruction probes on RoboTwin data.
For \method{}, we read the 128 high-dimensional pre-MLP scene features;
for the alternatives, we use final-layer patch features.
Depth AbsRel measures agreement with normalized VGGT pseudo-depth,
while a frozen SigLIP text encoder supports balanced instruction
matching with different-task negatives.

\paragraph{Analysis.}
Figure ~\ref{fig:plato-probe} shows that \method{} achieves a favorable
compactness--informativeness trade-off.
It obtains the lowest depth AbsRel ($0.0337$), a 24.4\%
reduction relative to VGGT-$\Omega$ final layer features, while maintaining a high instruction-matching
accuracy of $98.77\%$, comparable to the strongest semantic
representations. VGGT-$\Omega$'s native depth decoder fuses multi-layer
features, whereas \method{} consolidates
them into its final representation, helping explain its stronger
depth readout under final-feature probing.
At the same time, \method{} uses only 128 tokens, fewer than all
alternatives (196--576 tokens).
Together, these results show that \method{} compresses strong geometric
and semantic information into a compact world-state representation.

\subsubsection{Why 3D? Why Discrete?}
\label{sec:why3d}

\paragraph{Experimental setup.}
We compare against three alternative forms of future state
supervision that differ in target representation and prediction interface.
On RoboTwin2.0, we train all variants for 40k steps from Qwen3.5-2B
with randomly initialized action experts.
Cosmos~\citep{nvidia2025cosmos} predicts discrete 2D appearance tokens autoregressively;
continuous pre-VQ regression autoregressively predicts the corresponding
continuous scene features; and a LingBot-VLA 2.0-inspired
Depth--DINO baseline~\citep{lingbotvla2} uses learned queries to regress
dense future depth and semantic features.
\vspace{-4mm}
\begin{table*}[t]
\centering
\small
\caption{\textbf{Prediction interfaces and tokenizer design choices.}
(a) RoboTwin2.0 success rates (\%) with alternative future-state
objectives.
(b) RoboTwin2.0 success rates (\%) under a fixed $\pi_{0.5}$ post-training
recipe, using \method{} supervision from tokenizers trained with
or without FDM/IDM objectives.
(c) Reconstruction and dynamics losses on 100 held-out ABC-130k
samples, using all, half, or a quarter of the training dataset families.}
\label{tab:plato_design_comparisons}
\setlength{\tabcolsep}{2pt}
\renewcommand{\arraystretch}{1.15}
\scriptsize

\begin{minipage}[c]{0.37\textwidth}
\vspace{0pt}
\centering
{\footnotesize\textbf{(a) Prediction interfaces}}
\par\vspace{2mm}

\resizebox{\linewidth}{!}{%
\begin{tabular}{@{}lccc@{}}
\toprule
Future target & Clean & Random. & Combined \\
\midrule
None (action only)
& 69.80 & 70.62 & 70.21 \\

Cosmos discrete 2D
& \cellcolor{tablebest}73.72
& 70.20
& \cellcolor{tablesecond}71.96 \\

Continuous pre-VQ 3D
& 69.54
& \cellcolor{tablesecond}70.80
& 70.17 \\

Depth--DINO queries
& 66.14 & 66.90 & 66.52 \\

\midrule
\textbf{\method{} discrete 3D}
& \cellcolor{tablesecond}\textbf{73.48}
& \cellcolor{tablebest}\textbf{73.02}
& \cellcolor{tablebest}\textbf{73.25} \\
\bottomrule
\end{tabular}%
}
\end{minipage}\hfill%
\begin{minipage}[c]{0.18\textwidth}
\vspace{0pt}
\centering
{\footnotesize\textbf{(b) FDM/IDM}}
\par\vspace{2mm}

\resizebox{\linewidth}{!}{%
\begin{tabular}{@{}lcc@{}}
\toprule
Condition & \xmark & \cmark \\
\midrule
Clean
& 86.52
& \cellcolor{tablebest}\textbf{87.34} \\

Random.
& 86.42
& \cellcolor{tablebest}\textbf{86.80} \\

Combined
& 86.47
& \cellcolor{tablebest}\textbf{87.07} \\
\bottomrule
\end{tabular}%
}
\end{minipage}\hfill%
\begin{minipage}[c]{0.32\textwidth}
\vspace{2pt}
\centering
{\footnotesize\textbf{(c) Training-source coverage}}
\par\vspace{2mm}

\resizebox{\linewidth}{!}{%
\begin{tabular}{@{}lccc@{}}
\toprule
Loss $\downarrow$ & Full & $1/2$ & $1/4$ \\
\midrule
Depth
& \cellcolor{tablebest}\textbf{0.0080}
& 0.0087
& \cellcolor{tablesecond}0.0086 \\

Pointmap
& \cellcolor{tablebest}\textbf{0.00073}
& \cellcolor{tablesecond}0.00077
& 0.00079 \\

DINO
& \cellcolor{tablebest}\textbf{0.2699}
& 0.3014
& \cellcolor{tablesecond}0.2968 \\

FDM
& \cellcolor{tablebest}\textbf{0.1093}
& 0.1362
& \cellcolor{tablesecond}0.1305 \\

IDM
& \cellcolor{tablebest}\textbf{0.0201}
& \cellcolor{tablesecond}0.0278
& 0.0347 \\
\bottomrule
\end{tabular}%
}
\end{minipage}
\end{table*}
\paragraph{Analysis.}
The benefits of future-state supervision depend on how the target
is represented and predicted, not simply on adding an auxiliary loss.
\method{} achieves the highest combined success, 73.25\%
(+3.04 points over action-only;
Table~\ref{tab:plato_design_comparisons}(a)).
Cosmos performs similarly on clean scenes but trails by 2.82 points
under randomization, consistent with an advantage for action-relevant
3D targets over appearance reconstruction.
Continuous pre-VQ and Depth--DINO regression trail \method{} by
3.08 and 6.73 points, respectively, and neither improves combined
success over action-only training.
Together, these results favor \method{}'s joint design:
action-relevant 3D world states, represented discretely and predicted
autoregressively.

\subsubsection{Dynamics Supervision and Training-Source Diversity}

\paragraph{Experimental setup.}
We compare tokenizers with and without FDM/IDM objectives under the
same downstream $\pi_{0.5}$ action/flow recipe.
Separately, we train on all, half, or a quarter of the dataset families
and evaluate the same 100 ABC-130k~\citep{allshire2026scalable} samples, excluded from tokenizer
training.

\paragraph{Analysis.}
FDM/IDM supervision raises combined RoboTwin2.0 success from
86.47\% to 87.07\% (+0.60 points; Table~\ref{tab:plato_design_comparisons}(b)), suggesting that dynamics constraints help \method{} retain
information more useful for downstream policy learning.
The full training mixture also achieves the lowest loss across all
five held-out ABC-130k metrics
(Table~\ref{tab:plato_design_comparisons}(c)),
supporting the value of broad training-source coverage for
out-of-distribution reconstruction and dynamics prediction.

\section{Conclusion}
\label{sec:conclusion}

We introduced \method{}, a compact world-state interface that unifies
VLA perception and prediction. Across simulation and real-world tasks, future-state supervision
improves downstream control when applied during pretraining or
post-training, while context further strengthens viewpoint robustness.
Our central insight is that a unified world-state modality does more
than enrich VLA inputs: it can reshape
the learned representations toward greater 3D awareness and
cross-view consistency.
However, there are two limitations. First, the limited coverage of tokenizer training data may constrain \method{}'s generalization to a broader range of scenes and interactions.
Second, its reliance on VGGT-generated targets may propagate teacher
errors into the learned representation, potentially limiting the
fidelity of the encoded world state.

\subsection*{AI use statement.}

Generative AI tools were used to support research ideation and the organization of methodological and experimental workflows, including brainstorming possible formulations, refining the presentation of the method, and suggesting directions for analysis. They were also used to retrieve and identify related work, draft portions of the manuscript, improve readability, and assist with LaTeX formatting. The authors made all final decisions regarding the method, experimental design, implementation, experimental execution, analysis, and interpretation of the results. All AI-assisted ideas, retrieved references, and manuscript text were reviewed and independently verified by the authors. The authors take full responsibility for the final content of this work.

\subsection*{Reproducibility Statement}
We provide implementation and experimental details throughout the paper and appendix to support reproducibility of our main findings. Section~\ref{sec:method} describes the world-state representation, tokenizer learning objectives, and integration into VLA models as future-state supervision and current-scene context. Section~\ref{sec:experiments} presents the real-world and simulation settings, baseline comparisons, representation analyses, and ablation studies. Detailed tokenizer configurations, training-data composition, sampling, preprocessing, and loss formulations are provided in Appendix~\ref{app:plato_implementation}. Appendix~\ref{app:training_hparams} reports the training budgets, batch sizes, optimization settings, loss weights, and future-state offsets. We further specify the alternative future-target implementations in Appendix~\ref{app:alternative} and the geometry-probing and cross-view analysis protocols in Appendix~\ref{app:analysis_protocol}.
\bibliography{iclr2027_conference}

\begin{thebibliography}{49}
\providecommand{\natexlab}[1]{#1}
\providecommand{\url}[1]{\texttt{#1}}
\expandafter\ifx\csname urlstyle\endcsname\relax
  \providecommand{\doi}[1]{doi: #1}\else
  \providecommand{\doi}{doi: \begingroup \urlstyle{rm}\Url}\fi

\bibitem[Agarwal et~al.(2025)Agarwal, Ali, Bala, Balaji, Barker, Cai, Chattopadhyay, Chen, Cui, Ding, et~al.]{nvidia2025cosmos}
Niket Agarwal, Arslan Ali, Maciej Bala, Yogesh Balaji, Erik Barker, Tiffany Cai, Prithvijit Chattopadhyay, Yongxin Chen, Yin Cui, Yifan Ding, et~al.
\newblock Cosmos world foundation model platform for physical ai.
\newblock \emph{arXiv preprint arXiv:2501.03575}, 2025.

\bibitem[Allshire et~al.(2026)Allshire, Singh, Singh, Rashid, Choi, McAllister, Yu, Chen, Huang, Abbeel, et~al.]{allshire2026scalable}
Arthur Allshire, Himanshu~Gaurav Singh, Ritvik Singh, Adam Rashid, Hongsuk Choi, David McAllister, Justin Yu, Yiyuan Chen, Huang Huang, Pieter Abbeel, et~al.
\newblock Scalable behavior cloning with open data, training, and evaluation.
\newblock \emph{arXiv preprint arXiv:2606.27375}, 2026.

\bibitem[Bi et~al.(2026)Bi, Tan, Xie, Wang, Huang, Liu, Zhao, Feng, Xiang, Rong, et~al.]{bi2026motus}
Hongzhe Bi, Hengkai Tan, Shenghao Xie, Zeyuan Wang, Shuhe Huang, Haitian Liu, Ruowen Zhao, Yao Feng, Chendong Xiang, Yinze Rong, et~al.
\newblock Motus: A unified latent action world model.
\newblock In \emph{Proceedings of the IEEE/CVF Conference on Computer Vision and Pattern Recognition}, pp.\  35101--35113, 2026.

\bibitem[Black et~al.(2024)Black, Brown, Driess, Esmail, Equi, Finn, Fusai, Groom, Hausman, Ichter, et~al.]{black2024pi0}
Kevin Black, Noah Brown, Danny Driess, Adnan Esmail, Michael Equi, Chelsea Finn, Niccolo Fusai, Lachy Groom, Karol Hausman, Brian Ichter, et~al.
\newblock $\pi_0 $: A vision-language-action flow model for general robot control, 2024.

\bibitem[Brohan et~al.(2022)Brohan, Brown, Carbajal, Chebotar, Dabis, Finn, Gopalakrishnan, Hausman, Herzog, Hsu, et~al.]{brohan2022rt}
Anthony Brohan, Noah Brown, Justice Carbajal, Yevgen Chebotar, Joseph Dabis, Chelsea Finn, Keerthana Gopalakrishnan, Karol Hausman, Alex Herzog, Jasmine Hsu, et~al.
\newblock Rt-1: Robotics transformer for real-world control at scale.
\newblock \emph{arXiv preprint arXiv:2212.06817}, 2022.

\bibitem[Brohan et~al.(2023)Brohan, Brown, Carbajal, Chebotar, Chen, Choromanski, Ding, Driess, Dubey, Finn, et~al.]{brohan2023rt2}
Anthony Brohan, Noah Brown, Justice Carbajal, Yevgen Chebotar, Xi~Chen, Krzysztof Choromanski, Tianli Ding, Danny Driess, Avinava Dubey, Chelsea Finn, et~al.
\newblock Rt-2: Vision-language-action models transfer web knowledge to robotic control.
\newblock \emph{arXiv preprint arXiv:2307.15818}, 2023.

\bibitem[Bu et~al.(2025{\natexlab{a}})Bu, Cai, Chen, Cui, Ding, Feng, Gao, He, Hu, Huang, et~al.]{bu2025agibot}
Qingwen Bu, Jisong Cai, Li~Chen, Xiuqi Cui, Yan Ding, Siyuan Feng, Shenyuan Gao, Xindong He, Xuan Hu, Xu~Huang, et~al.
\newblock Agibot world colosseo: A large-scale manipulation platform for scalable and intelligent embodied systems.
\newblock \emph{arXiv preprint arXiv:2503.06669}, 2025{\natexlab{a}}.

\bibitem[Bu et~al.(2025{\natexlab{b}})Bu, Yang, Cai, Gao, Ren, Yao, Luo, and Li]{bu2505univla}
Qingwen Bu, Yanting Yang, Jisong Cai, Shenyuan Gao, Guanghui Ren, Maoqing Yao, Ping Luo, and Hongyang Li.
\newblock Univla: Learning to act anywhere with task-centric latent actions.
\newblock \emph{arXiv preprint arXiv:2505.06111}, 2025{\natexlab{b}}.

\bibitem[Cen et~al.(2025)Cen, Huang, Yuan, Li, Yuan, Yu, Hou, Jiang, Guo, Li, et~al.]{cen2025rynnvla}
Jun Cen, Siteng Huang, Yuqian Yuan, Kehan Li, Hangjie Yuan, Chaohui Yu, Bohan Hou, Yuming Jiang, Jiayan Guo, Xin Li, et~al.
\newblock Rynnvla-002: A unified vision-language-action and world model.
\newblock \emph{arXiv preprint arXiv:2511.17502}, 2025.

\bibitem[Chen et~al.(2025)Chen, Chen, Chen, Cai, Liu, Li, Liang, Lin, Ge, Gu, et~al.]{chen2025robotwin}
Tianxing Chen, Zanxin Chen, Baijun Chen, Zijian Cai, Yibin Liu, Zixuan Li, Qiwei Liang, Xianliang Lin, Yiheng Ge, Zhenyu Gu, et~al.
\newblock Robotwin 2.0: A scalable data generator and benchmark with strong domain randomization for robust bimanual robotic manipulation.
\newblock \emph{arXiv preprint arXiv:2506.18088}, 2025.

\bibitem[Chen et~al.(2026{\natexlab{a}})Chen, Chen, Li, Tang, Su, Lu, Wan, Chen, Liu, Yan, et~al.]{chen2026robodojo}
Tianxing Chen, Yue Chen, Zixuan Li, Junyuan Tang, Kailun Su, Haoran Lu, Weijie Wan, Baijun Chen, Songling Liu, Haowen Yan, et~al.
\newblock Robodojo: A unified sim-and-real benchmark for comprehensive evaluation of generalist robot manipulation policies.
\newblock \emph{arXiv preprint arXiv:2607.04434}, 2026{\natexlab{a}}.

\bibitem[Chen et~al.(2026{\natexlab{b}})Chen, Liu, Cheng, Yang, Li, Yu, Liang, Su, Gan, Wang, et~al.]{chen2026dmuon}
Vincent Chen, Starrick Liu, Regis Cheng, Dance Yang, Shalfun Li, Ryan Yu, Lucy Liang, Hang Su, Roy Gan, Hao Wang, et~al.
\newblock Dmuon: Efficient distributed muon training with near-adam overhead.
\newblock \emph{arXiv preprint arXiv:2606.27153}, 2026{\natexlab{b}}.

\bibitem[Community(2026)]{community2026starvla}
StarVLA Community.
\newblock Starvla: A lego-like codebase for vision-language-action model developing.
\newblock \emph{arXiv preprint arXiv:2604.05014}, 2026.

\bibitem[Fei et~al.(2025)Fei, Wang, Shi, Dai, Cai, Qian, Ji, He, Zhang, Fei, et~al.]{fei2025libero}
Senyu Fei, Siyin Wang, Junhao Shi, Zihao Dai, Jikun Cai, Pengfang Qian, Li~Ji, Xinzhe He, Shiduo Zhang, Zhaoye Fei, et~al.
\newblock Libero-plus: In-depth robustness analysis of vision-language-action models.
\newblock \emph{arXiv preprint arXiv:2510.13626}, 2025.

\bibitem[Intelligence et~al.(2025)Intelligence, Black, Brown, Darpinian, Dhabalia, Driess, Esmail, Equi, Finn, Fusai, et~al.]{black2025pi05}
Physical Intelligence, Kevin Black, Noah Brown, James Darpinian, Karan Dhabalia, Danny Driess, Adnan Esmail, Michael Equi, Chelsea Finn, Niccolo Fusai, et~al.
\newblock $\pi_{0.5} $: a vision-language-action model with open-world generalization.
\newblock \emph{arXiv preprint arXiv:2504.16054}, 2025.

\bibitem[Jiang et~al.(2025)Jiang, Yuan, Liu, Lu, Cui, Liu, Cheng, Gao, Xu, and Zhao]{jiang2025galaxea}
Tao Jiang, Tianyuan Yuan, Yicheng Liu, Chenhao Lu, Jianning Cui, Xiao Liu, Shuiqi Cheng, Jiyang Gao, Huazhe Xu, and Hang Zhao.
\newblock Galaxea open-world dataset and g0 dual-system vla model.
\newblock \emph{arXiv preprint arXiv:2509.00576}, 2025.

\bibitem[Khazatsky et~al.(2024)Khazatsky, Pertsch, Nair, Balakrishna, Dasari, Karamcheti, Nasiriany, Srirama, Chen, Ellis, et~al.]{khazatsky2024droid}
Alexander Khazatsky, Karl Pertsch, Suraj Nair, Ashwin Balakrishna, Sudeep Dasari, Siddharth Karamcheti, Soroush Nasiriany, Mohan~Kumar Srirama, Lawrence~Yunliang Chen, Kirsty Ellis, et~al.
\newblock Droid: A large-scale in-the-wild robot manipulation dataset.
\newblock \emph{arXiv preprint arXiv:2403.12945}, 2024.

\bibitem[Kim et~al.(2024)Kim, Pertsch, Karamcheti, Xiao, Balakrishna, Nair, Rafailov, Foster, Lam, Sanketi, et~al.]{kim2024openvla}
Moo~Jin Kim, Karl Pertsch, Siddharth Karamcheti, Ted Xiao, Ashwin Balakrishna, Suraj Nair, Rafael Rafailov, Ethan Foster, Grace Lam, Pannag Sanketi, et~al.
\newblock Openvla: An open-source vision-language-action model.
\newblock \emph{arXiv preprint arXiv:2406.09246}, 2024.

\bibitem[Li et~al.(2026{\natexlab{a}})Li, Wen, Peng, Peng, and Zhu]{li2025pointvla}
Chengmeng Li, Junjie Wen, Yaxin Peng, Yan Peng, and Yichen Zhu.
\newblock Pointvla: Injecting the 3d world into vision-language-action models.
\newblock \emph{IEEE Robotics and Automation Letters}, 11\penalty0 (3):\penalty0 2506--2513, 2026{\natexlab{a}}.

\bibitem[Li et~al.(2026{\natexlab{b}})Li, Song, Zhao, Wang, Ding, Wang, Zeng, and Li]{li2025spatialforcing}
Fuhao Li, Wenxuan Song, Han Zhao, Jingbo Wang, Pengxiang Ding, Donglin Wang, Long Zeng, and Haoang Li.
\newblock Spatial forcing: Implicit spatial representation alignment for vision-language-action model.
\newblock In \emph{International Conference on Learning Representations}, volume 2026, pp.\  132324--132345, 2026{\natexlab{b}}.

\bibitem[Liu et~al.(2023)Liu, Zhu, Gao, Feng, Liu, Zhu, and Stone]{liu2023libero}
Bo~Liu, Yifeng Zhu, Chongkai Gao, Yihao Feng, Qiang Liu, Yuke Zhu, and Peter Stone.
\newblock Libero: Benchmarking knowledge transfer for lifelong robot learning.
\newblock \emph{Advances in Neural Information Processing Systems}, 36:\penalty0 44776--44791, 2023.

\bibitem[Liu et~al.(2026)Liu, Dong, Ye, Yuan, Jiang, Yang, Cao, Liu, Sun, Guo, et~al.]{liu2026g05autoregressivestreamrobot}
Yicheng Liu, Zibin Dong, Baijun Ye, Tianyuan Yuan, Tao Jiang, Anqi Yang, Shicheng Cao, Haonan Liu, Yue Sun, Zihan Guo, et~al.
\newblock G0. 5: One autoregressive stream for robot reasoning and action.
\newblock \emph{arXiv preprint arXiv:2608.11739}, 2026.

\bibitem[Luo et~al.(2026)Luo, Wang, Zhang, Zheng, Xi, Xu, Xu, Yuan, Zhang, Wang, et~al.]{luo2026being}
Hao Luo, Ye~Wang, Wanpeng Zhang, Sipeng Zheng, Ziheng Xi, Chaoyi Xu, Haiweng Xu, Haoqi Yuan, Chi Zhang, Yiqing Wang, et~al.
\newblock Being-h0. 5: Scaling human-centric robot learning for cross-embodiment generalization.
\newblock \emph{arXiv preprint arXiv:2601.12993}, 2026.

\bibitem[Ma et~al.(2026)Ma, Cai, Xu, Li, Yang, Tian, Cao, Zhu, Qiu, Yang, et~al.]{ma2026internvlaa15}
Haoxiang Ma, Junhao Cai, Xiaoxu Xu, Hao Li, Yuyin Yang, Yang Tian, Jiafei Cao, Hongrui Zhu, Zherui Qiu, Yuqiang Yang, et~al.
\newblock Internvla-a1. 5: Unifying understanding, latent foresight, and action for compositional generalization.
\newblock \emph{arXiv preprint arXiv:2607.04988}, 2026.

\bibitem[Mur-Labadia et~al.(2026)Mur-Labadia, Muckley, Bar, Assran, Sinha, Rabbat, LeCun, and Ballas]{murlabadia2026vjepa21unlockingdense}
Lorenzo Mur-Labadia, Matthew Muckley, Amir Bar, Mido Assran, Koustuv Sinha, Mike Rabbat, Yann LeCun, and Nicolas Ballas.
\newblock V-jepa 2.1: Unlocking dense features in video self-supervised learning.
\newblock In \emph{European Conference on Computer Vision}, pp.\  671--689. Springer, 2026.

\bibitem[Nasiriany et~al.(2024)Nasiriany, Maddukuri, Zhang, Parikh, Lo, Joshi, Mandlekar, and Zhu]{nasiriany2024robocasa}
Soroush Nasiriany, Abhiram Maddukuri, Lance Zhang, Adeet Parikh, Aaron Lo, Abhishek Joshi, Ajay Mandlekar, and Yuke Zhu.
\newblock Robocasa: Large-scale simulation of everyday tasks for generalist robots.
\newblock \emph{arXiv preprint arXiv:2406.02523}, 2024.

\bibitem[Punamiya et~al.(2026)Punamiya, Kareer, Liu, Citron, Qiu, Cai, Gavryushin, Chen, Liconti, Zhu, et~al.]{punamiya2026egoverse}
Ryan Punamiya, Simar Kareer, Zeyi Liu, Josh Citron, Ri-Zhao Qiu, Xiongyi Cai, Alexey Gavryushin, Jiaqi Chen, Davide Liconti, Lawrence~Y Zhu, et~al.
\newblock Egoverse: An egocentric human dataset for robot learning from around the world.
\newblock \emph{arXiv preprint arXiv:2604.07607}, 2026.

\bibitem[Qu et~al.(2025)Qu, Song, Chen, Yao, Ye, Ding, Wang, Gu, Zhao, Wang, et~al.]{qu2025spatialvla}
Delin Qu, Haoming Song, Qizhi Chen, Yuanqi Yao, Xinyi Ye, Yan Ding, Zhigang Wang, JiaYuan Gu, Bin Zhao, Dong Wang, et~al.
\newblock Spatialvla: Exploring spatial representations for visual-language-action model.
\newblock \emph{arXiv preprint arXiv:2501.15830}, 2025.

\bibitem[Sim{\'e}oni et~al.(2025)Sim{\'e}oni, Vo, Seitzer, Baldassarre, Oquab, Jose, Khalidov, Szafraniec, Yi, Ramamonjisoa, et~al.]{siméoni2025dinov3}
Oriane Sim{\'e}oni, Huy~V Vo, Maximilian Seitzer, Federico Baldassarre, Maxime Oquab, Cijo Jose, Vasil Khalidov, Marc Szafraniec, Seungeun Yi, Micha{\"e}l Ramamonjisoa, et~al.
\newblock Dinov3.
\newblock \emph{arXiv preprint arXiv:2508.10104}, 2025.

\bibitem[Song et~al.(2026)Song, Li, Zhou, Yuan, Chen, Lin, and Wang]{song2026vga}
Zijian Song, Qichang Li, Jiawei Zhou, Zhenlong Yuan, Tianshui Chen, Liang Lin, and Guangrun Wang.
\newblock Robotic manipulation is vision-to-geometry mapping (f (v)→ g): Vision-geometry backbones over language and video models.
\newblock 2026.

\bibitem[Sun et~al.(2024)Sun, Yu, Cui, Zhang, Zhang, Wang, Gao, Liu, Huang, and Wang]{sun2024emu}
Quan Sun, Qiying Yu, Yufeng Cui, Fan Zhang, Xiaosong Zhang, Yueze Wang, Hongcheng Gao, Jingjing Liu, Tiejun Huang, and Xinlong Wang.
\newblock {Emu}: Generative pretraining in multimodality.
\newblock In \emph{International conference on learning representations}, volume 2024, pp.\  12352--12380, 2024.

\bibitem[Tian et~al.(2025)Tian, Yang, Zeng, Wang, Lin, Dong, and Pang]{tian2025seer}
Yang Tian, Sizhe Yang, Jia Zeng, Ping Wang, Dahua Lin, Hao Dong, and Jiangmiao Pang.
\newblock Predictive inverse dynamics models are scalable learners for robotic manipulation.
\newblock In \emph{International Conference on Learning Representations}, volume 2025, pp.\  92033--92052, 2025.

\bibitem[Tian et~al.(2026)Tian, Yang, Xie, Cai, Shi, Gao, Liu, Jiang, Qiu, Yuan, et~al.]{tian2026interndata}
Yang Tian, Yuyin Yang, Yiman Xie, Zetao Cai, Xu~Shi, Ning Gao, Hangxu Liu, Xuekun Jiang, Zherui Qiu, Feng Yuan, et~al.
\newblock Interndata-a1: Pioneering high-fidelity synthetic data for pre-training generalist policy.
\newblock In \emph{Proceedings of the IEEE/CVF Conference on Computer Vision and Pattern Recognition}, pp.\  976--985, 2026.

\bibitem[Tschannen et~al.(2025)Tschannen, Gritsenko, Wang, Naeem, Alabdulmohsin, Parthasarathy, Evans, Beyer, Xia, Mustafa, et~al.]{tschannen2025siglip2multilingualvisionlanguage}
Michael Tschannen, Alexey Gritsenko, Xiao Wang, Muhammad~Ferjad Naeem, Ibrahim Alabdulmohsin, Nikhil Parthasarathy, Talfan Evans, Lucas Beyer, Ye~Xia, Basil Mustafa, et~al.
\newblock Siglip 2: Multilingual vision-language encoders with improved semantic understanding, localization, and dense features.
\newblock \emph{arXiv preprint arXiv:2502.14786}, 2025.

\bibitem[Van Den~Oord et~al.(2017)Van Den~Oord, Vinyals, et~al.]{vandenoord2017vqvae}
Aaron Van Den~Oord, Oriol Vinyals, et~al.
\newblock Neural discrete representation learning.
\newblock \emph{Advances in neural information processing systems}, 30, 2017.

\bibitem[Walke et~al.(2023)Walke, Black, Zhao, Vuong, Zheng, Hansen-Estruch, He, Myers, Kim, Du, et~al.]{walke2023bridgedata}
Homer~Rich Walke, Kevin Black, Tony~Z Zhao, Quan Vuong, Chongyi Zheng, Philippe Hansen-Estruch, Andre~Wang He, Vivek Myers, Moo~Jin Kim, Max Du, et~al.
\newblock Bridgedata v2: A dataset for robot learning at scale.
\newblock In \emph{Conference on robot learning}, pp.\  1723--1736. PMLR, 2023.

\bibitem[Wang et~al.(2026)Wang, Chen, Zhang, Karaev, Sch{\"o}nberger, Labatut, Bojanowski, Novotny, Vedaldi, and Rupprecht]{wang2026vggtomega}
Jianyuan Wang, Minghao Chen, Shangzhan Zhang, Nikita Karaev, Johannes Sch{\"o}nberger, Patrick Labatut, Piotr Bojanowski, David Novotny, Andrea Vedaldi, and Christian Rupprecht.
\newblock {VGGT}-{Omega}.
\newblock \emph{arXiv preprint arXiv:2605.15195}, 2026.

\bibitem[Wu et~al.(2024)Wu, Hou, Liu, Che, Ju, Yang, Li, Zhao, Xu, Yang, et~al.]{wu2024robomind}
Kun Wu, Chengkai Hou, Jiaming Liu, Zhengping Che, Xiaozhu Ju, Zhuqin Yang, Meng Li, Yinuo Zhao, Zhiyuan Xu, Guang Yang, et~al.
\newblock Robomind: Benchmark on multi-embodiment intelligence normative data for robot manipulation.
\newblock \emph{arXiv preprint arXiv:2412.13877}, 2024.

\bibitem[Wu et~al.(2025)Wu, Liu, Xie, Wang, Li, Yang, Li, Zhu, Wu, Liu, et~al.]{wu2025robocoin}
Shihan Wu, Xuecheng Liu, Shaoxuan Xie, Pengwei Wang, Xinghang Li, Bowen Yang, Zhe Li, Kai Zhu, Hongyu Wu, Yiheng Liu, et~al.
\newblock Robocoin: An open-sourced bimanual robotic data collection for integrated manipulation.
\newblock \emph{arXiv preprint arXiv:2511.17441}, 2025.

\bibitem[Wu et~al.(2026{\natexlab{a}})Wu, Lu, Wang, Yang, Liu, Wang, Zhu, Sun, Wang, Ma, et~al.]{wu2026pragmatic}
Wei Wu, Fan Lu, Yunnan Wang, Shuai Yang, Shi Liu, Fangjing Wang, Qian Zhu, He~Sun, Yong Wang, Shuailei Ma, et~al.
\newblock A pragmatic vla foundation model.
\newblock \emph{arXiv preprint arXiv:2601.18692}, 2026{\natexlab{a}}.

\bibitem[Wu et~al.(2026{\natexlab{b}})Wu, Wang, Lu, Sun, Liu, Wang, Yan, Wang, Ma, Wang, et~al.]{lingbotvla2}
Wei Wu, Fangjing Wang, Fan Lu, He~Sun, Shi Liu, Yunnan Wang, Yibin Yan, Yong Wang, Shuailei Ma, Xinyang Wang, et~al.
\newblock From foundation to application: Improving vla models in practice.
\newblock \emph{arXiv preprint arXiv:2607.06403}, 2026{\natexlab{b}}.

\bibitem[Yang et~al.(2026)Yang, Zeng, Lin, Chang, Qi, Xiao, Liu, Chen, Chen, Huo, et~al.]{yang2026abot}
Yandan Yang, Shuang Zeng, Tong Lin, Xinyuan Chang, Dekang Qi, Junjin Xiao, Haoyun Liu, Ronghan Chen, Yuzhi Chen, Dongjie Huo, et~al.
\newblock Abot-m0: Vla foundation model for robotic manipulation with action manifold learning.
\newblock \emph{arXiv preprint arXiv:2602.11236}, 2026.

\bibitem[Ye et~al.(2025)Ye, Jang, Jeon, Joo, Yang, Peng, Mandlekar, Tan, Chao, Lin, et~al.]{ye2024lapa}
Seonghyeon Ye, Joel Jang, Byeongguk Jeon, Se~June Joo, Jianwei Yang, Baolin Peng, Ajay Mandlekar, Reuben Tan, Yu-Wei Chao, Bill~Yuchen Lin, et~al.
\newblock Latent action pretraining from videos.
\newblock In \emph{International Conference on Learning Representations}, volume 2025, pp.\  28213--28239, 2025.

\bibitem[Ye et~al.(2026)Ye, Ge, Zheng, Gao, Yu, Kurian, Indupuru, Tan, Zhu, Xiang, et~al.]{ye2026dreamzero}
Seonghyeon Ye, Yunhao Ge, Kaiyuan Zheng, Shenyuan Gao, Sihyun Yu, George Kurian, Suneel Indupuru, You~Liang Tan, Chuning Zhu, Jiannan Xiang, et~al.
\newblock World action models are zero-shot policies.
\newblock \emph{arXiv preprint arXiv:2602.15922}, 2026.

\bibitem[Yu et~al.(2024)Yu, Weber, Deng, Shen, Cremers, and Chen]{yu2024titok}
Qihang Yu, Mark Weber, Xueqing Deng, Xiaohui Shen, Daniel Cremers, and Liang-Chieh Chen.
\newblock An image is worth 32 tokens for reconstruction and generation.
\newblock \emph{Advances in Neural Information Processing Systems}, 37:\penalty0 128940--128966, 2024.

\bibitem[Yu et~al.(2026)Yu, Zhang, Liu, Liu, Kang, Li, Shi, Ma, Yang, Pan, et~al.]{yu2026wall}
Ryan Yu, Pushi Zhang, Starrick Liu, Brae Liu, Miracle Kang, Shalfun Li, Lights Shi, Ellie Ma, Ping Yang, Chris Pan, et~al.
\newblock Wall-oss-0.5 technical report.
\newblock \emph{arXiv preprint arXiv:2605.30877}, 2026.

\bibitem[Zhen et~al.(2024)Zhen, Qiu, Chen, Yang, Yan, Du, Hong, and Gan]{zhen20243dvla}
Haoyu Zhen, Xiaowen Qiu, Peihao Chen, Jincheng Yang, Xin Yan, Yilun Du, Yining Hong, and Chuang Gan.
\newblock {3D-VLA}: A 3d vision-language-action generative world model.
\newblock \emph{arXiv preprint arXiv:2403.09631}, 2024.

\bibitem[Zheng et~al.(2025)Zheng, Wang, Reed, Bjorck, Fang, Hu, Jang, Kundalia, Lin, Magne, et~al.]{zheng2025flare}
Ruijie Zheng, Jing Wang, Scott Reed, Johan Bjorck, Yu~Fang, Fengyuan Hu, Joel Jang, Kaushil Kundalia, Zongyu Lin, Loic Magne, et~al.
\newblock Flare: Robot learning with implicit world modeling.
\newblock \emph{arXiv preprint arXiv:2505.15659}, 2025.

\bibitem[Zheng et~al.(2026)Zheng, Niu, Xie, Wang, Xu, Jiang, Casta{\~n}eda, Hu, Tan, Fu, et~al.]{zheng2026egoscale}
Ruijie Zheng, Dantong Niu, Yuqi Xie, Jing Wang, Mengda Xu, Yunfan Jiang, Fernando Casta{\~n}eda, Fengyuan Hu, You~Liang Tan, Letian Fu, et~al.
\newblock Egoscale: Scaling dexterous manipulation with diverse egocentric human data.
\newblock \emph{arXiv preprint arXiv:2602.16710}, 2026.

\end{thebibliography}
\bibliographystyle{iclr2027_conference}
\appendix
\newpage
\section{Appendix}
\label{app:appendix}

\subsection{\method{} implementation details}
\label{app:plato_implementation}

\subsubsection{Network architecture}
\label{app:dimensions}

The frozen VGGT-$\Omega$ backbone provides patch features from 24 layers,
with feature width 2048. At each layer, 128 learned scene queries attend
to the corresponding features from all available views. The scene-query
encoder has width 1024 and 16 attention heads. A stack of self-attention
blocks then processes the scene tokens before projection to the
16-dimensional pre-quantization features $U_t$.

Each row of $U_t\in\mathbb{R}^{128\times16}$ is assigned to one of
16,384 codebook entries by cosine similarity, as in
Equation~\ref{eq:plato_quantization}. The selected vectors are passed
through the recovery decoder to obtain $Z_t$. The camera-conditioned
reconstruction decoder and both dynamics heads read $Z_t$.
The high-dimensional pre-MLP features used in the representation
comparison have shape $128\times1024$; they precede the projection
that produces $U_t$ and are a different readout from the
$128\times16$ continuous targets in Appendix~\ref{app:continuous_target}.

\begin{table}[htbp]
\centering
\small
\caption{\method{} tokenizer architecture.}
\label{tab:app_plato_config}
\begin{tabularx}{\linewidth}{@{}lX@{}}
\toprule
Component & Configuration \\
\midrule
VGGT-$\Omega$ & 24 layers; feature width 2048; frozen \\
Scene-query encoder & 128 queries; width 1024; 24 layers; 16 heads \\
Pre-VQ transformer & 16 layers \\
Quantization & One codebook; 16,384 entries; code dimension 16 \\
Bottleneck attention & 16 heads \\
Head-mixing / projection / expansion & Widths 512 / 256 / 512 \\
Recovery decoder & TiTok-style~\citep{yu2024titok}; width 1024; 12 layers \\
Camera adapter & Three views; $16\times16$ spatial queries; 16 heads \\
Dynamics heads & State width 20; 4 layers; 8 heads; horizon 32 \\
\bottomrule
\end{tabularx}
\end{table}

The backbone remains frozen throughout tokenizer training. The scene
queries, student transformers, bottleneck projections, recovery decoder,
camera-conditioned decoder, and prediction heads receive gradient updates.
Codebook vectors are updated by exponential moving average (EMA).

\subsubsection{Training data and sampling}
\label{app:dataset}

The tokenizer corpus contains 16 datasets, with 1,645,918 episode entries
and 1,157,054,248 runtime frames in the data inventory.
Table~\ref{tab:app_dataset_distribution} lists the sources. These counts
describe tokenizer training; the VLA pretraining mixture in the main
paper contains 1.01M episodes.

\begin{table}[htbp]
\centering
\small
\caption{Sources used to train the tokenizer. Dataset counts refer to
named sources, before splitting them into local sampling families.}
\label{tab:app_dataset_distribution}
\begin{tabularx}{\linewidth}{@{}lcX@{}}
\toprule
Group & Datasets & Sources \\
\midrule
Core benchmarks & 4 & RoboTwin~\citep{chen2025robotwin}, RoboDojo~\citep{chen2026robodojo}, RoboCasa~\citep{nasiriany2024robocasa}, LIBERO~\citep{liu2023libero} \\
Open-source datasets & 10 & Agibot World~\citep{bu2025agibot}, Bridge~\citep{walke2023bridgedata}, DROID~\citep{khazatsky2024droid}, EgoVerse~\citep{punamiya2026egoverse},
InternData-A1~\citep{tian2026interndata}, RoboCOIN~\citep{wu2025robocoin}, EgoScale~\citep{zheng2026egoscale}, Galaxea~\citep{jiang2025galaxea}, RoboMIND~\citep{wu2024robomind}, RT-1~\citep{brohan2022rt} \\
Internal datasets & 2 & Internal real-robot and UMI data \\
\bottomrule
\end{tabularx}
\end{table}

\begin{figure}[htbp]
\centering
\includegraphics[width=0.99\linewidth]{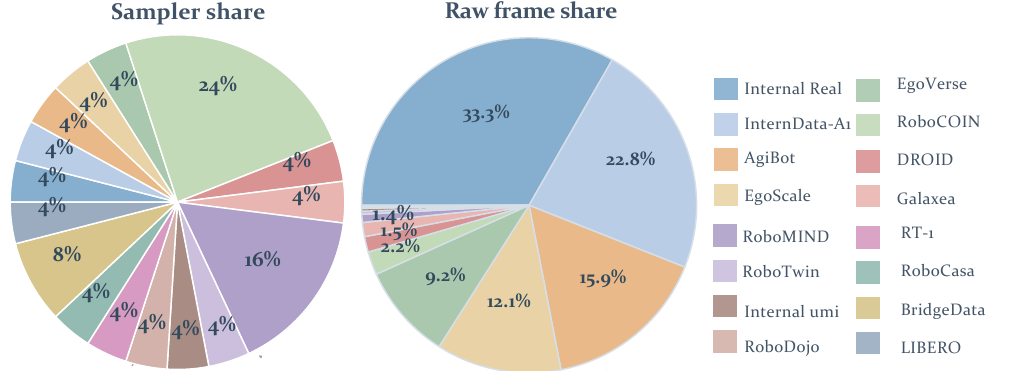}
\caption{Tokenizer training data. Left: nominal shares of sampled
windows under family-balanced sampling. Right: shares of runtime frames
in the data inventory.}
\label{fig:app_cross_view}
\end{figure}

The sampler uses 25 local families, each with weight 1 and a
20,000-window cap. A family therefore contributes $1/25=4\%$ of the
nominal sampling quota. RoboCOIN is split into six families (24\%),
RoboMIND into four (16\%), and Bridge into two (8\%). Each of the
remaining seven open-source datasets contributes one family (4\%).
The four core benchmarks contribute 16\% in total, and the two internal
datasets contribute 8\%. Figure~\ref{fig:app_cross_view} distinguishes
these nominal sampling shares from the fractions of frames in the
underlying inventory.

The inventory contains 384,961,961 frames from the internal real-robot
source, 3,310,048 from RoboTwin, 1,427,717 from RoboDojo, 559,340 from
RoboCasa, and 204,843 from LIBERO. The other sources account for the
remaining frames.

Observations use three camera slots: head, left wrist, and right wrist,
with role IDs 0, 1, and 2. Robot states contain absolute end-effector poses
and gripper states; Euler rotations are converted to row-wise 6D
rotation representations. Each tokenizer training window contains a
current observation, a 32-step action horizon, and a future observation
at interval $h$. VGGT inputs use 256-pixel resolution and patch size 16.
Camera-validity and robot-state masks are retained when computing the
losses. VLA future-state offsets are listed separately in
Appendix~\ref{app:training_hparams}.

\subsubsection{Camera-conditioned query decoding}
\label{app:camera_queries}

For each output camera, the decoder constructs a spatial query grid
conditioned on camera role and calibration. Its inputs include the role
ID, intrinsics, extrinsics, and view- and pose-validity flags. Extrinsics
are converted to a camera center and a 6D rotation. Camera centers are
expressed relative to the valid head camera and scaled by the median
non-reference camera baseline. Intrinsics are normalized by image width
and height. An MLP embeds the resulting 13-dimensional geometry vector;
invalid pose metadata is replaced by a learned null-pose embedding.

For view $v$, the queries are
\begin{equation}
Q_v = Q_{\mathrm{grid}} + Q_{\mathrm{coord}} + Q_{\mathrm{shared}}
      + E_{\mathrm{role}}(r_v) + E_{\mathrm{geom}}(g_v),
\end{equation}
where the first three terms are the learned spatial grid, 2D coordinate
features, and a shared learned query embedding. The queries cross-attend
to $Z_t$, followed by a residual feed-forward block and layer
normalization. Outputs are stacked over views and reshaped to
$[B,V,H_{\mathrm{grid}},W_{\mathrm{grid}},D]$ for dense prediction.
All views read the same recovered scene representation. During training,
camera-pose dropout replaces selected valid pose conditions with the
null-pose embedding.




\subsubsection{Commitment and codebook-diversity losses}
\label{app:commitment}

We compute both terms separately for the current and future observations.
For each $\tau\in\{t,t+h\}$, let $B$ be the local batch size, $N=128$
the number of scene slots, and $D=16$ the code dimension.
Let $\hat u_{bi}^{\tau}$ be the unit-normalized pre-VQ feature of sample $b$
at slot $i$, and let $q_{bi}^{\tau}$ be its selected unit code vector.
The commitment term is
\begin{equation}
C_{\tau}=\frac{1}{BND}\sum_{b=1}^{B}\sum_{i=1}^{N}
\left\|\hat u_{bi}^{\tau}-\operatorname{sg}(q_{bi}^{\tau})\right\|_2^2.
\end{equation}
The codebook is updated by exponential moving average.

For diversity, we average soft assignments over the local batch at each
slot, compute the negative entropy of each resulting distribution, and
average over slots. With $K=16{,}384$ unit code vectors $e_k$, we use
\begin{equation}
\begin{aligned}
p_{bik}^{\tau}
&=\frac{\exp(10\langle\hat u_{bi}^{\tau},e_k\rangle)}
{\sum_{j=1}^{K}\exp(10\langle\hat u_{bi}^{\tau},e_j\rangle)},
\qquad
\bar p_{ik}^{\tau}=\frac{1}{B}\sum_{b=1}^{B}p_{bik}^{\tau},\\
V_{\tau}
&=\frac{1}{N}\sum_{i=1}^{N}\sum_{k=1}^{K}
\bar p_{ik}^{\tau}\log\!\left(\max\{\bar p_{ik}^{\tau},10^{-5}\}\right).
\end{aligned}
\end{equation}
In Equation~\ref{eq:plato_tokenizer_loss},
$\mathcal{L}_{\mathrm{com}}=\sum_{\tau} C_{\tau}$ and
$\mathcal{L}_{\mathrm{div}}=\sum_{\tau} V_{\tau}$.
The quantizer weights these terms by 0.25 and 0.01, respectively.
The trainer multiplies their sum by 0.1, giving effective coefficients
$\lambda_{\mathrm{com}}=0.025$ and $\lambda_{\mathrm{div}}=0.001$.

\subsubsection{Reconstruction and dynamics losses}
\label{app:losses}

Depth, pointmap, and DINO targets are provided by the frozen
VGGT-$\Omega$ teacher. Reconstruction is evaluated on the decoder
outputs from $Z_t$ and $Z_{t+h}$, with equal weight for the two times as
in Equation~\ref{eq:plato_reconstruction}.

The pointwise depth error is
\begin{equation}
\ell_d=\operatorname{SmoothL1}
\left(\log(\max(\hat d,10^{-5})),
      \log(\max(d,10^{-5}))\right).
\end{equation}
Invalid or non-positive teacher depths are masked out; a finite
replacement is used before evaluating the logarithm. Confidence weights
are normalized by their per-view mean and clipped to $[0,10]$.
The pointmap loss uses Smooth-$L_1$ and retains a target only when all
three coordinates are finite. The DINO loss is the cosine distance
between predicted and teacher patch features. Losses use masked means,
with depth additionally weighted by confidence. View-validity masks are
applied before the per-sample reduction.

The forward model predicts $Z_{t+h}$ from $(Z_t,s_t,s_{t+h},h)$, with
the target $Z_{t+h}$ detached. Its loss combines Smooth-$L_1$ and cosine
distance. The inverse model predicts $s_{t+h}$ from
$(Z_t,Z_{t+h},s_t,h)$ using masked Smooth-$L_1$.
Samples without valid state transitions are excluded from the dynamics
loss reduction. Both models operate on recovered quantized features,
as in Equation~\ref{eq:plato_dynamics_losses}.

\subsubsection{Input augmentation and consistency}
\label{app:robustness}

We apply view dropout and Gaussian image noise when forming augmented
observations. View dropout includes head-only inputs. Gaussian noise is
applied with probability 0.30; its standard deviation is sampled from
$(0.002,0.005,0.01,0.02)$ with probabilities
$(0.50,0.30,0.15,0.05)$, respectively. The consistency branch starts at
step 1,000 and reaches its full weight at step 5,000.

For an augmented observation, the reference is a clean encoding of the
same scene. The clean pass does not update the codebook, and its features
and code assignments are detached. With $E_{\mathrm{code}}$ denoting
the matrix of codebook vectors, the code-consistency loss is
\begin{equation}
\ell_{\mathrm{code}}
=\frac{1}{\log 16384}\operatorname{CE}\left(
\frac{\operatorname{normalize}(U^{\mathrm{aug}})
      \operatorname{normalize}(E_{\mathrm{code}})^\top}{0.1},
\operatorname{sg}(c^{\mathrm{clean}})\right).
\end{equation}
Normalization is along the feature dimension, and cross-entropy is
averaged over scene positions. Feature consistency uses
\begin{equation}
\ell_{\mathrm{feat}}
=\frac{1}{128}\sum_{i=1}^{128}
\left[1-\cos\left(u_i^{\mathrm{aug}},
                  \operatorname{sg}(u_i^{\mathrm{clean}})\right)\right].
\end{equation}
For each term, losses from the current and future observations are
averaged, followed by a batch mean. Both outer weights are 0.1.



\subsubsection{Training stages and objective weights}
\label{app:schedules}

Training begins with current-scene reconstruction through the continuous
encoder. We then introduce vector quantization and jointly optimize
reconstruction and forward--inverse dynamics on the recovered features.
Commitment, diversity, and augmented-to-clean consistency regularize
this quantized stage. Table~\ref{tab:app_loss_weights} gives the effective coefficients in
Equation~\ref{eq:plato_tokenizer_loss} after accounting for the internal
quantizer weights described in Appendix~\ref{app:commitment}.
The reconstruction weights apply after each loss is divided by its
exponential moving average (decay 0.99, floor $10^{-6}$) and scaled by
0.05. The dynamics weights reach their listed values at step 4,000.

\begin{table}[htbp]
\centering
\small
\caption{Effective objective weights for quantized tokenizer training.}
\label{tab:app_loss_weights}
\begin{tabular}{@{}lr@{}}
\toprule
Objective & Weight \\
\midrule
Depth / pointmap / DINO reconstruction & 1.0 / 1.0 / 1.0 \\
Forward / inverse dynamics & 0.05 / 0.05 \\
Commitment & 0.025 \\
Codebook diversity & 0.001 \\
Code / pre-VQ feature consistency & 0.1 / 0.1 \\
\bottomrule
\end{tabular}
\end{table}

\subsubsection{VLA supervision and current-scene context}
\label{app:vla_interface}

The tokenizer is frozen for VLA training. Future-state supervision uses
the 128 discrete IDs $c_{t+h}$ as autoregressive targets. 
We average the cross-entropy over the 128 prediction positions and combine it with the original action objective using the experiment-specific coefficient reported in the training configuration tables.
The action branches cannot attend to the future-state
targets. A policy trained with supervision alone does not run the
tokenizer or generate future-state tokens during action inference.

For current-scene context, continuous pre-VQ features $U_t$ are mapped
into the VLM embedding space by a trainable linear projection.
Alternatively, the current IDs $c_t$ index a trainable policy embedding
table, distinct from the tokenizer's VQ codebook. Both forms provide
128 context positions alongside RGB and language inputs. These policies
encode the current observation at inference time.

The LIBERO-Plus context experiment starts from the same
\method{}-supervised checkpoint and uses action-only downstream
post-training, with or without continuous current-scene context.
The flower-insertion experiment compares action-only training,
future-state supervision, and future-state supervision with discrete
current-scene context. All three flower-insertion variants are trained
with the same fixed camera viewpoint.

\subsection{Detailed representation analysis}
\label{app:analysis_protocol}

\subsubsection{Layer-wise geometry probes}
\label{app:probe_protocol}

We freeze the Wall-OSS checkpoints after 70k pretraining steps and fit
matched linear ridge probes to the vision merger, decoder layers
6, 12, 18, and 24, and the final normalized VLM output. Train,
validation, and test splits have disjoint episode identities. Depth and
normal targets are patch-aligned: LIBERO and RoboTwin use VGGT
pseudo-geometry, while RoboCasa uses simulator ground truth. Ridge
strength is selected on the validation split before evaluation on the
test split.

Table~\ref{tab:app_full_layerwise_geometry} reports all six readouts.
The averages in the main paper give each readout equal weight.
Layer 24 is measured before the final normalization and is therefore
reported separately from the final normalized output.

\begin{table}[htbp]
\centering
\small
\setlength{\tabcolsep}{5pt}
\renewcommand{\arraystretch}{1.12}
\caption{Layer-wise geometry probes on frozen VLA features. Values are
averaged over test frames using valid image patches. LIBERO and
RoboTwin use VGGT pseudo-geometry, with depth RMSE in median-normalized
relative units. RoboCasa uses simulator ground truth, with depth RMSE
in metres. Normal error is in degrees. Lower is better for every metric;
bold marks the better value within each pair.}
\label{tab:app_full_layerwise_geometry}
\begin{tabular}{@{}lrrrrrr@{}}
\toprule
& \multicolumn{2}{c}{Depth AbsRel $\downarrow$}
& \multicolumn{2}{c}{Depth RMSE $\downarrow$}
& \multicolumn{2}{c}{Normal error ($^\circ$) $\downarrow$} \\
\cmidrule(lr){2-3}
\cmidrule(lr){4-5}
\cmidrule(lr){6-7}
Representation
& Action-only & $+$ \method{}
& Action-only & $+$ \method{}
& Action-only & $+$ \method{} \\
\midrule

\multicolumn{7}{l}{\textbf{LIBERO --- VGGT pseudo-geometry}} \\
Vision merger
& 0.0949 & \textbf{0.0783}
& 0.1717 & \textbf{0.1544}
& 6.76 & \textbf{5.33} \\
Layer 6
& 0.0911 & \textbf{0.0723}
& 0.1665 & \textbf{0.1472}
& 6.75 & \textbf{5.09} \\
Layer 12
& 0.0983 & \textbf{0.0743}
& 0.1752 & \textbf{0.1496}
& 7.36 & \textbf{5.25} \\
Layer 18
& 0.1049 & \textbf{0.0770}
& 0.1852 & \textbf{0.1542}
& 7.88 & \textbf{5.54} \\
Layer 24
& 0.0996 & \textbf{0.0786}
& 0.1820 & \textbf{0.1566}
& 8.26 & \textbf{6.00} \\
Final
& 0.0974 & \textbf{0.0777}
& 0.1787 & \textbf{0.1560}
& 8.14 & \textbf{6.16} \\
\midrule

\multicolumn{7}{l}{\textbf{RoboTwin --- VGGT pseudo-geometry}} \\
Vision merger
& 0.0568 & \textbf{0.0527}
& 0.0725 & \textbf{0.0694}
& 9.15 & \textbf{8.74} \\
Layer 6
& 0.0547 & \textbf{0.0499}
& 0.0711 & \textbf{0.0660}
& 9.31 & \textbf{8.70} \\
Layer 12
& 0.0569 & \textbf{0.0520}
& 0.0741 & \textbf{0.0686}
& 9.64 & \textbf{8.99} \\
Layer 18
& 0.0592 & \textbf{0.0540}
& 0.0770 & \textbf{0.0716}
& 9.90 & \textbf{9.26} \\
Layer 24
& 0.0587 & \textbf{0.0553}
& 0.0768 & \textbf{0.0727}
& 9.99 & \textbf{9.56} \\
Final
& 0.0577 & \textbf{0.0548}
& 0.0752 & \textbf{0.0715}
& 9.92 & \textbf{9.65} \\
\midrule

\multicolumn{7}{l}{\textbf{RoboCasa --- simulator ground truth}} \\
Vision merger
& 0.1513 & \textbf{0.1167}
& 0.1775 & \textbf{0.1395}
& 14.85 & \textbf{11.16} \\
Layer 6
& 0.1504 & \textbf{0.1184}
& 0.1786 & \textbf{0.1402}
& 15.23 & \textbf{11.01} \\
Layer 12
& 0.1555 & \textbf{0.1227}
& 0.1852 & \textbf{0.1453}
& 15.95 & \textbf{11.29} \\
Layer 18
& 0.1643 & \textbf{0.1303}
& 0.1936 & \textbf{0.1544}
& 16.89 & \textbf{11.82} \\
Layer 24
& 0.1686 & \textbf{0.1365}
& 0.1955 & \textbf{0.1586}
& 17.47 & \textbf{12.75} \\
Final
& 0.1671 & \textbf{0.1374}
& 0.1941 & \textbf{0.1598}
& 17.33 & \textbf{12.85} \\
\bottomrule
\end{tabular}
\end{table}

\subsubsection{Cross-view t-SNE}
\label{app:tsne_protocol}

We analyze the three flower-insertion checkpoints trained for 20k steps:
flow-only, flow with \method{} supervision, and flow with supervision
and current \method{} context. For each observation, the 768 RGB tokens
from three camera streams are mean-pooled before the first VLM block
to obtain one 2048-dimensional vector. Language, state-text, and
\method{} context tokens are excluded from this readout.

The analysis uses 82 pairs of observations matched by normalized
progress in two episodes with different camera configurations. The same
164 observations are used for every checkpoint. The two episodes may
also differ in object layout, so the pairs are progress-matched
observations rather than simultaneous captures of an identical scene.

Each checkpoint is projected independently. We first apply PCA with
50 components, without per-channel standardization, and then t-SNE
with perplexity 30, early exaggeration 12, cosine distance, random
initialization, automatic learning rate, random seed 0, and 2,000
iterations. Silhouette scores use Euclidean distances and camera
configuration as the label. Trustworthiness uses Euclidean
10-nearest-neighbor structure from PCA-50 to t-SNE.

\begin{table}[htbp]
\centering
\small
\setlength{\tabcolsep}{4pt}
\renewcommand{\arraystretch}{1.12}
\caption{Camera-configuration separation in pooled RGB features.
Lower silhouette scores indicate less separation in the corresponding
space. Higher trustworthiness indicates better preservation of local
neighborhoods by t-SNE. All readouts exclude \method{} context tokens.}
\label{tab:app_rgb_cross_view_metrics}
\begin{tabular*}{\linewidth}{@{\extracolsep{\fill}}lccc@{}}
\toprule
Metric & Flow-only & \shortstack{$+$ \method{}\\supervision}
& \shortstack{$+$ \method{} context\\$+$ supervision} \\
\midrule
Original RGB silhouette & 0.09441 & 0.09674 & \textbf{0.05968} \\
PCA-50 silhouette       & 0.09917 & 0.10012 & \textbf{0.06198} \\
t-SNE silhouette       & 0.12842 & 0.13112 & \textbf{0.00187} \\
Trustworthiness        & 0.93714 & 0.94342 & \textbf{0.95833} \\
\bottomrule
\end{tabular*}
\end{table}

Adding current context reduces the original-feature silhouette from
0.09674 to 0.05968 and the PCA-50 silhouette from 0.10012 to 0.06198.
The corresponding t-SNE values are 0.13112 and 0.00187.
The supervision-only and context-plus-supervision variants share the
same initialization, training data, RGB augmentation, and future-state
objective. Since the readout precedes the first VLM block, the measured
difference is in the RGB features learned during training.

\subsection{Alternative target implementation details}
\label{app:alternative}

The alternative-target comparison uses Qwen3.5-2B with randomly
initialized action experts, trained on RoboTwin2.0 for 40k steps.
Each auxiliary target is derived from the observation at $t+32$, with
a 32-step action horizon. The action objective is
\begin{equation}
\mathcal{L}_{\mathrm{action}}
=\mathcal{L}_{\mathrm{AR}}+10\mathcal{L}_{\mathrm{flow}},
\qquad
\mathcal{L}_{\mathrm{total}}
=\mathcal{L}_{\mathrm{action}}
 +\lambda_{\mathrm{aux}}\mathcal{L}_{\mathrm{aux}}.
\end{equation}
The auxiliary encoders are frozen. Auxiliary branches read the observed
prefix and are isolated from the action branches. The configurations
in Table~\ref{tab:app_alternative_target_config} differ in target type,
view coverage, prediction length, and auxiliary weight.

\begin{table}[htbp]
\centering
\small
\setlength{\tabcolsep}{5pt}
\caption{Alternative future-state targets on RoboTwin2.0. Prediction
slots exclude branch delimiters. Cosmos additionally predicts EOS;
the two regression branches do not use categorical EOS supervision.}
\label{tab:app_alternative_target_config}
\begin{tabular}{@{}lcccl@{}}
\toprule
Target & Views & Prediction slots & Target shape
& $\lambda_{\mathrm{aux}}$ \\
\midrule
PLATO discrete 3D & 3 & 128 & 128 categorical IDs
& 0.1 \\
Cosmos & 1 & 256 & 256 categorical IDs & 0.1 \\
Continuous pre-VQ & 3 & 128 & $128\times16$ & 1.0 \\
Depth--DINO & 3 & 8 & $756\times(1+1024)$ & 0.1 \\
\bottomrule
\end{tabular}
\end{table}

\subsubsection{Cosmos discrete 2D target}
\label{app:cosmos}

We resize the future front-view image to $256\times256$ and rescale
pixel values from $[0,1]$ to $[-1,1]$. The frozen
Cosmos-0.1-Tokenizer-DI16x16 encoder produces a $16\times16$ index map
over a 64,000-entry vocabulary. The map is flattened in row-major order
and its IDs are mapped to policy vocabulary entries. Wrist views are
not used as targets in this configuration.

The sequence is placed between BOS and EOS in the auxiliary branch.
Shifted teacher forcing uses BOS to predict the first code, each code
to predict the next, and the final code to predict EOS. Let
$y_{1:256}$ be the flattened code map, $y_{257}=\mathrm{EOS}$, and
$\mathcal{P}_t$ be the observed prefix. The loss is
\begin{equation}
\mathcal{L}_{\mathrm{Cosmos}}
=-\frac{1}{257}\sum_{i=1}^{257}
\log p_{\theta}\left(y_i\mid\mathcal{P}_t,\mathrm{BOS},y_{<i}\right),
\end{equation}
with outer weight 0.1. The auxiliary block follows the FAST action
block in sequence order, but the attention mask prevents it from
reading action tokens and prevents either action branch from reading
the future-image targets.

\subsubsection{Continuous pre-VQ target}
\label{app:continuous_target}

Following continuous visual autoregression~\citep{sun2024emu}, this
variant predicts the pre-VQ features of the frozen \method{} encoder.
The three future views produce
$U_{t+32}\in\mathbb{R}^{128\times16}$. Targets are detached and
normalized:
\begin{equation}
\bar u_i=\frac{\operatorname{sg}(u_i)}
{\max(\|u_i\|_2,\epsilon)},\qquad \epsilon=10^{-6}.
\end{equation}
The pre-quantization projection is retained; code IDs are not used as
regression labels.

The BOS hidden state predicts $\bar u_1$. For $i>1$, the position
containing the projected target $\bar u_{i-1}$ predicts $\bar u_i$.
The input adapter is
\begin{equation}
a_i=W_{\mathrm{in}}\operatorname{LN}(\bar u_i)+b_{\mathrm{in}}.
\end{equation}
The 128 prediction readouts come from BOS and the first 127 continuous
target positions. The branch is causal and isolated from both action
branches.

A separate LayerNorm--linear head maps each selected hidden state
$h_i$ to a 16-dimensional prediction:
\begin{equation}
\hat u_i=W_{\mathrm{out}}\operatorname{LN}(h_i)+b_{\mathrm{out}},
\qquad
\bar{\hat u}_i=\frac{\hat u_i}{\max(\|\hat u_i\|_2,\epsilon)}.
\end{equation}
The auxiliary loss is
\begin{equation}
\label{eq:app_continuous_future_loss}
\mathcal{L}_{\mathrm{preVQ}}
=\frac{1}{128}\sum_{i=1}^{128}
\left[1-\bar{\hat u}_i^\top\bar u_i
 +0.1\operatorname{SmoothL1}_{\beta=0.1}
       \left(\bar{\hat u}_i,\bar u_i\right)\right].
\end{equation}
Smooth-$L_1$ is averaged over the 16 feature coordinates. The loss is
then averaged over positions and the batch, with outer weight 1.0.
Continuous targets and their delimiters are excluded from discrete
cross-entropy supervision. The input adapter and prediction head are
trainable; the future-observation encoder remains frozen.

\subsubsection{Depth--DINO query target}
\label{app:query_target}

The frozen VGGT-$\Omega$ teacher processes three future views at
$224\times288$ resolution. Each view produces a $14\times18$ grid,
giving 756 target locations. At each location, the target contains
one log-depth value and one 1024-dimensional DINO feature.

A depth pixel is valid when its depth is finite and positive and its
confidence is finite. Invalid pixels receive zero weight. Within each
view, confidence weights are divided by their spatial mean and clipped
to $[0,10]$. For patch region $\mathcal{R}_j$, the target is
\begin{equation}
D_j=
\frac{\sum_{p\in\mathcal{R}_j}w_p
             \log\!\left(\max(d_p,10^{-5})\right)}
     {\sum_{p\in\mathcal{R}_j}w_p}.
\end{equation}
The numerator and denominator are area-pooled separately. A patch
enters the depth loss only if its pooled denominator exceeds $10^{-6}$
and its camera view is valid. The DINO target
$f_j\in\mathbb{R}^{1024}$ is normalized to unit length.

Eight learned query embeddings are inserted into the auxiliary branch.
They contain no future-image features and use a causal mask to read
the observed prefix without reading the action branches. Their final
hidden states form $Q\in\mathbb{R}^{8\times d}$.
Two independent resampling heads produce
\begin{equation}
\hat D=f_{\mathrm{depth}}(Q)\in\mathbb{R}^{756\times1},
\qquad
\hat F=f_{\mathrm{DINO}}(Q)\in\mathbb{R}^{756\times1024}.
\end{equation}
Each head applies LayerNorm and a linear projection to obtain
256-dimensional memory, then cross-attends to it with 756 learned
output queries in one four-head attention block. A residual
feed-forward block with GELU and hidden width 256 is followed by
LayerNorm and a linear output layer. The depth and DINO heads have
separate query banks and parameters.

Let $\mathcal{V}_d$ contain valid depth patches across the batch and
$\mathcal{V}_g$ contain patches from valid camera views. The losses are
\begin{align}
\mathcal{L}_{\mathrm{depth}}
&=\frac{1}{|\mathcal{V}_d|}\sum_{j\in\mathcal{V}_d}
\operatorname{SmoothL1}_{\beta=0.1}(\hat D_j,D_j),\\
\mathcal{L}_{\mathrm{DINO}}
&=\frac{1}{|\mathcal{V}_g|}\sum_{j\in\mathcal{V}_g}
\left[1-\cos(\hat F_j,f_j)\right].
\end{align}
Depth and semantic masks are separate: an invalid depth estimate does
not remove the corresponding DINO target. The combined objective is
\begin{equation}
\mathcal{L}_{\mathrm{query}}
=0.5\mathcal{L}_{\mathrm{depth}}+0.5\mathcal{L}_{\mathrm{DINO}},
\end{equation}
with outer weight 0.1. The query inputs are learned parameters, so this
branch does not use shifted future-feature teacher forcing. The teacher
and dense prediction heads are used during training only.

\subsection{Training hyperparameters and future-state offsets}
\label{app:training_hparams}

Table~\ref{tab:training_recipes} lists the VLA training settings.
All listed recipes use DMuon~\citep{chen2026dmuon}, a learning rate of $5\times10^{-5}$,
a cosine schedule, and 1k warmup steps. The large-scale comparison
starts both variants from the same pretrained Wall-OSS checkpoint and
trains for 70k steps on the same 1.01M-episode mixture. One variant
uses action losses alone; the other also uses future-state supervision.
Both then receive matched action-only downstream post-training.

\begin{table}[htbp]
\centering
\small
\setlength{\tabcolsep}{3pt}
\renewcommand{\arraystretch}{1.15}
\caption{VLA training recipes. Loss entries give outer coefficients.
The action-only controls omit the auxiliary objective. A dash indicates
that downstream training uses no future-state target.}
\label{tab:training_recipes}
\begin{tabularx}{\linewidth}{@{}Xccccp{2.55cm}@{}}
\toprule
Experiment & Steps & Target & GPUs & Batch & Loss weights \\
\midrule
Large-scale VLA pretraining & 70k & $t+32$ & 24 & 432
& AR 1; flow 10; \method{} 0.1 \\
RoboTwin downstream post-training & 100k & -- & 16 & 288
& AR 1; flow 10 \\
LIBERO / RoboCasa-Human50 downstream post-training & 20k & -- & 8 & 144
& AR 1; flow 10 \\
Alternative-target comparison & 40k & $t+32$ & 8 & 128
& AR 1; flow 10; auxiliary weight in Table~\ref{tab:app_alternative_target_config} \\
Real-world post-training & 20k & $t+16$ & 8 & 128
& Flow 1; \method{} 0.01 \\
\bottomrule
\end{tabularx}
\end{table}

Downstream post-training uses 100k steps on RoboTwin2.0 and 20k steps
on LIBERO and RoboCasa-Human50. Policies post-trained on LIBERO are
evaluated on LIBERO-Plus. The real-world experiments start from
$\pi_{0.5}$ and use 20k post-training steps on cable-tie threading,
conveyor-belt sorting, Wuji dexterous-hand toy grasping, and sequential
insertion of three flowers. These four tasks are excluded from
tokenizer training.

\subsection{Transfer across VLA initializations}
\label{app:paradigm_transfer}

Table~\ref{tab:app_paradigm_transfer} collects the matched comparisons
for $\pi_{0.5}$, Wall-OSS, and Qwen3.5-2B with randomly initialized
action experts. For Wall-OSS, future-state supervision is applied in
the 70k-step pretraining stage, followed by action-only downstream
post-training. For $\pi_{0.5}$ and Qwen3.5-2B, it is applied during
the respective 20k-step real-world and 40k-step RoboTwin recipes.

\begin{table}[htbp]
\centering
\small
\setlength{\tabcolsep}{4pt}
\renewcommand{\arraystretch}{1.12}
\caption{Success rates (\%) with and without \method{} supervision.
Gains are percentage-point differences between the displayed values
within each initialization and evaluation setting.}
\label{tab:app_paradigm_transfer}
\begin{tabularx}{\linewidth}{@{}lXccc@{}}
\toprule
Initialization & Evaluation & Action only & $+$\method{} & Gain \\
\midrule
$\pi_{0.5}$ & Real-world nominal / randomized
& 73.75 / 47.92 & 85.42 / 73.33 & +11.67 / +25.41 \\
Wall-OSS & RoboTwin clean / randomized
& 88.08 / 88.60 & 89.72 / 89.18 & +1.64 / +0.58 \\
Wall-OSS & LIBERO-Plus & 81.25 & 88.82 & +7.57 \\
Wall-OSS & RoboCasa-Human50 & 48.67 & 55.00 & +6.33 \\
Qwen3.5-2B & RoboTwin clean / randomized
& 69.80 / 70.62 & 73.48 / 73.02 & +3.68 / +2.40 \\
Qwen3.5-2B & RoboTwin combined & 70.21 & 73.25 & +3.04 \\
\bottomrule
\end{tabularx}
\end{table}

Within each comparison, the variants share the initialization, training
data, action horizon, optimizer, and evaluation protocol. Absolute
success rates across rows also reflect differences in the backbone,
training stage, and evaluation suite.

\subsection{Real-World Experiment Details}
\label{app:real_world}

\paragraph{Hardware and tasks.}
We evaluate four real-world tasks across three robotic platforms and
end effectors.
Cable-tie threading uses a Tianji robotic arm equipped with
Gripper-H, an H-shaped press-actuated gripper.
Conveyor-belt sorting and sequential flower insertion use the EX001
dual-arm platform equipped with Gripper-G, a G-shaped finger-driven
gripper.
Toy grasping uses the first-generation Wuji dexterous hand.
The tasks respectively evaluate precision insertion, dynamic
manipulation, long-horizon manipulation, and dexterous grasping.
All task data are excluded from \method{} tokenizer training.

\paragraph{Generalization settings.}
Each task is evaluated under both its nominal configuration and one
task-specific perturbation.
For cable-tie threading, we replace the tablecloth and cable-tie box;
for conveyor sorting, we introduce distractor objects; for Wuji
grasping, we change the illumination.
For flower insertion, we shift the deployment viewpoint by changing
\texttt{lift\_waist} from $0.37$ to $0.40$ and camera pitch from
$0.25$ to $0.05$.
These perturbations preserve the task objective while changing visual
appearance or observation geometry.

\paragraph{Evaluation protocol.}
We compare $\pi_{0.5}$, LingBot-VLA 2.0, and $\pi_{0.5}$ with
\method{} supervision under the same task settings.
The context-plus-supervision variant is additionally evaluated on
flower insertion to assess viewpoint robustness.
Success is measured over complete task rollouts, and
Table~\ref{tab:real_world_full} reports successful trials over total
rollouts together with success rates.
The physical setups and representative full rollouts are shown in
the supplementary demo videos.

\begin{table*}[t]
\centering
\small
\caption{\textbf{Full real-world evaluation.}
Successes/rollouts are reported for nominal (N) and randomized (R)
settings; percentages are shown in parentheses.
The context-plus-supervision variant is evaluated only on flower insertion.}
\label{tab:real_world_full}
\setlength{\tabcolsep}{4pt}
\renewcommand{\arraystretch}{1.12}

\resizebox{\textwidth}{!}{%
\begin{tabular}{lcccccccc}
\toprule
& \multicolumn{2}{c}{Cable-tie threading}
& \multicolumn{2}{c}{Conveyor sorting}
& \multicolumn{2}{c}{Flower insertion}
& \multicolumn{2}{c}{Wuji grasping} \\
\cmidrule(lr){2-3}
\cmidrule(lr){4-5}
\cmidrule(lr){6-7}
\cmidrule(lr){8-9}
Method
& N & R & N & R & N & R & N & R \\
\midrule

LingBot-VLA 2.0
& 8/30 (26.67)
& 5/20 (25.00)
& 21/30 (70.00)
& 18/20 (90.00)
& 11/15 (73.33)
& 5/15 (33.33)
& 6/20 (30.00)
& 7/20 (35.00) \\

$\pi_{0.5}$
& 19/30 (63.33)
& 9/20 (45.00)
& 23/30 (76.67)
& 16/20 (80.00)
& 12/15 (80.00)
& 4/15 (26.67)
& 15/20 (75.00)
& 8/20 (40.00) \\

$\pi_{0.5}$ $+$ \method{} supervision
& 29/30 (96.67)
& 17/20 (85.00)
& 25/30 (83.33)
& 19/20 (95.00)
& 13/15 (86.67)
& 8/15 (53.33)
& 15/20 (75.00)
& 12/20 (60.00) \\

$\pi_{0.5}$ $+$ \method{} supervision $+$ context
& --
& --
& --
& --
& 14/15 (93.33)
& 14/15 (93.33)
& --
& -- \\

\bottomrule
\end{tabular}%
}
\end{table*}

\end{document}